\documentclass[11pt]{article}
\usepackage[T1]{fontenc}\usepackage[utf8]{inputenc}\usepackage{newtxtext}\usepackage{amsmath}\usepackage{newtxmath}\usepackage{microtype}
\usepackage[a4paper,margin=2.35cm]{geometry}
\usepackage{booktabs,graphicx,adjustbox,longtable,float}
\usepackage[numbers,sort&compress]{natbib}\usepackage{xurl,caption}
\usepackage[hidelinks]{hyperref}\hypersetup{pdftitle={When Hard Negatives Give Away the Answer in Cross-Modal Retrieval},pdfauthor={Menghao Fang}}
\newcommand{\cm}{Coverage-maximin}
\newtheorem{gallerydefinition}{Definition}
\newtheorem{galleryprop}{Proposition}
\newtheorem{gallerycor}{Corollary}
\title{\bfseries When Hard Negatives Give Away the Answer\\in Cross-Modal Retrieval}
\author{Menghao Fang\\[.35em]\small School of Disaster and Emergency Medicine, Tianjin University\\\small Tianjin, China\\\small\texttt{menghao@tju.edu.cn}}
\date{}
\begin{document}
\maketitle

\begin{abstract}
Selecting distractors that resemble the correct image can make the answer predictable from the candidate set alone. We reconstruct EVD-Bench Hard-10 from its published sampling rule. Choosing the image most similar on average to the other nine achieves 85\% accuracy, against 10\% by chance. We define gallery leakage as the advantage of the optimal gallery-only predictor over random guessing. We prove that this advantage vanishes if and only if the target distribution is uniform within every gallery of positive probability. Holding the gallery fixed and rotating each image into the target role with its own genuine query enforces this condition. In eight-way retrieval across three electroencephalography (EEG) cohorts, adding gallery centrality to the retrieval score improves accuracy with anchored targets but reduces it under uniform rotation.

To retain hard negatives, we introduce \cm. It weights galleries to equalize target frequencies across the image pool and guarantee minimum exposure to designated neighbors in multiple visual spaces. Across two text-to-image datasets and one speech-to-image dataset, it covers 100\% of the designated hard negatives in both four- and eight-way retrieval. At matched candidate similarity and identical query and scoring budgets, it reduces the root mean squared error in estimating full-protocol Top-1 accuracy by $0.428$--$0.672$ percentage points relative to multi-space Symmetric-Hard. We recommend reporting both gallery-only accuracy and the gain attributable to correctly paired queries.
\end{abstract}

\section{Introduction}
Can a model pick the right photograph from a set of similar images given a caption, a spoken description, or an EEG recording? Hard retrieval tasks test how well models distinguish subtle differences \citep{hodosh2013flickr,harwath2015speech,song2024}. Interpreting high accuracy as evidence of query understanding rests on a simple premise. The answer should be hard to guess from the candidates alone.

Choosing distractors based on the correct image constitutes \textbf{target-conditioned candidate sampling}. When all distractors are visual neighbors of the target, a model can solve the task in two ways. It can match the query to an image, or infer which image anchored the search for neighbors. We reconstructed the Hard-10 protocol described in the EVD-Bench preprint by selecting nine visual neighbors per target \citep{yu2026evdbench}. Across the 200 resulting galleries, mean similarity to the other candidates alone identifies the answer 85\% of the time.

Consider a four-way trial in which a participant saw a red apple. The distractors are a green apple, a red tomato, and a sliced apple. The green apple resembles the target in shape and the tomato in color, yet the two may have little in common. We call an image's mean similarity to the other candidates its \textbf{gallery centrality}. If the red apple has the highest centrality, choosing the most central image solves the trial.

Now hold the four photographs and their order fixed. Use each photograph once as the target, paired with the EEG recorded when the participant saw it. The centrality rule picks the red apple on all four trials and succeeds exactly once (25\%).

Models can exploit cues extraneous to a task, and changing distractors can alter model rankings \citep{geirhos2020shortcut,kapoor2023leakage,krichene2020,sampling2025recsys}. Even with identical candidates, changing how often each image is the answer within its gallery can change the score of a fixed rule.

\begin{figure}[!ht]
\centering
\includegraphics[width=\linewidth]{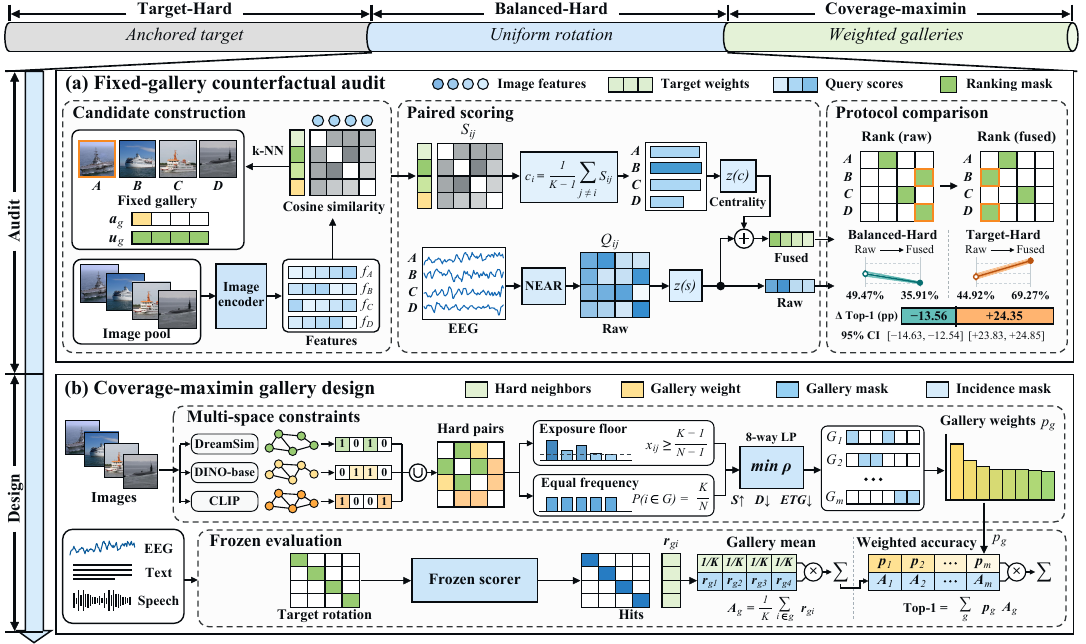}
\caption{Fixed-gallery audit and \cm. \textbf{(a)}~In Figure~\ref{fig:design}, adding centrality changes the top choice for queries B and D from D to A (orange outlines in the rank matrices). Bars show mean accuracy changes on four-way THINGS-EEG2 (Table~\ref{tab:reversal}). \textbf{(b)}~The upper row illustrates frequency and exposure constraints on gallery weights $p_g$ for eight-way retrieval. The lower row illustrates uniform rotation within galleries and weighting across galleries for four-way retrieval.}
\label{fig:overview}
\end{figure}

We use a fixed-gallery counterfactual to test whether a scoring advantage survives uniform target assignment. We hold the candidates, their order, and the gallery weights fixed. Benchmark design also requires controlling which images appear frequently and which hard neighbors might never occur together. Figure~\ref{fig:overview} connects the audit of existing galleries to the design of new ones. We make three contributions.

\begin{itemize}
\item \textbf{Characterizing gallery leakage.} We derive the optimal gallery-only accuracy from the sampling rule and give a necessary and sufficient condition for zero leakage. A decomposition of the accuracy gap shows when target reassignment can reverse the ordering of two scoring rules at fixed candidates and gallery weights.
\item \textbf{Measuring the effect of gallery cues.} Centrality beats chance on reconstructed EVD-Bench Hard-10 and on the official GeneCIS object tasks \citep{yu2026evdbench,vaze2023genecis}. Across three EEG cohorts, balancing the targets reverses the ordering of raw and centrality-augmented scoring and changes some frozen models' ranks. In text and speech retrieval, adding centrality changes which protocol favors a given model while preserving the ordering across models.
\item \textbf{Retaining hard neighbors for each target.} \cm\ constrains each target's exposure to designated neighbors while balancing targets within galleries and across the pool. We compare hard-negative coverage and finite-budget estimation error at matched similarity. Exhaustive enumeration on four-way ORHA identifies a boundary beyond which three geometric requirements cannot hold simultaneously.
\end{itemize}

\section{Related work}
\paragraph{Hard negatives and sampled evaluation.}
At training time, hard negatives determine which distinctions a contrastive loss emphasizes. At test time, they determine which candidates a model must rule out \citep{robinson2021,faghri2018vse}. In recommendation, changing the distractor distribution or target sampling scheme can alter offline rankings \citep{krichene2020,sampling2025recsys,canamares2020offline}. Inverse propensity weighting corrects selection bias from prior exposure, and discrete-choice tests can optimize distractors directly \citep{schnabel2016treatments,labutov2016}. Replacing distractors changes item difficulty. Reassigning targets within the same set changes which predictions receive credit. We isolate the latter effect by fixing both the candidates and each gallery's frequency.

\paragraph{Answer cues in the options.}
In natural language inference, the hypothesis alone predicts some labels \citep{gururangan2018}. SWAG uses adversarial filtering to reduce generation artifacts in answer options \citep{zellers2018}. Visual question answering studies vary answer distributions across training and test sets to probe reliance on priors \citep{agrawal2018vqa}. Closest to our setting, adversarial synthesis and counterfactual training address distractor similarity bias in multiple-choice visual question answering \citep{wang2023}. Other work permutes options for a fixed question to test position preferences \citep{pezeshkpour2024}. We hold the options and their order fixed and pair each option in turn with its own genuine query. This controls conditional target probabilities and permits paired comparisons of scoring rules on the same gallery.

Compositional vision--language tests increase difficulty through word substitutions, attribute and relation negatives, or lexical constraints \citep{shekhar2017foil,parcalabescu2022valse,zhao2022checklist,yuksekgonul2023aro,thrush2022winoground}. SugarCrepe uses adversarial filtering after finding that text alone reveals how some hard options were generated \citep{hsieh2023}. Images can carry similar cues. Shared embeddings support matching images to queries such as text and speech \citep{harwath2015speech,girdhar2023imagebind}. This lets us apply the same test across modalities by removing the query and measuring accuracy from images alone.

\paragraph{EEG-to-image retrieval.}
Early EEG classification studies \citep{spampinato2017eeg} raised questions about how temporal correlations induced by block designs affect accuracy \citep{li2021blocks}. Contrastive representations now support EEG decoding, retrieval, and reconstruction \citep{singh2024eeg,song2024,li2024atm}. AlignVis uses visual features aligned with human perception to improve decoding \citep{rajabi2025}, while EEG-EditBench uses controlled edits to test which visual attributes EEG distinguishes \citep{zhang2026edit}. We hold EEG recordings and images fixed and study how assembling them into retrieval trials affects accuracy.

\paragraph{Score calibration and query controls.}
Some images are near neighbors of many queries in high-dimensional spaces \citep{radovanovic2010hubness}. Inverted Softmax uses reference source items to downweight popular candidates in bilingual retrieval \citep{smith2017inverted}. Querybank Normalisation uses reference queries for cross-modal calibration \citep{bogolin2022querybank}, and DBNorm incorporates both query and candidate banks \citep{wang2023dbnorm}. Conditional noise-contrastive estimation accounts for the negative sampling distribution during fitting \citep{ma2018nce}. We use one reference query bank and ask how much of the calibration gain depends on correct pairing. EEG-EditBench and EVD-Bench both contrast matched and mismatched pairs \citep{zhang2026edit,yu2026evdbench}. We compare calibration gains for paired and independent queries with the model and galleries fixed, integrating over the empirical query distribution within each participant and fold for the independent control.

\section{How much does the gallery reveal?}
\label{sec:leakage-theory}
How often can an observer who knows the sampling rule but never sees the query identify the target? We quantify gallery leakage by the excess of this optimal success rate over chance.

Let $\mathcal I$ denote the image pool and $\pi_i=P(Y=i)$ the prior probability of target image $i$. Given $Y=i$, the controlled protocol independently draws a genuine query $Q\sim P(\cdot\mid i)$ and a gallery $G\sim P(G=\cdot\mid Y=i)$ consisting of the target and $K-1$ distractors, with $K\ge2$. The observable gallery $g$ includes the images, their order, and any metadata visible to the scorer. We sort candidates by image ID.

The protocol specifies two probabilities. The gallery weight $w_g=P(G=g)$ describes how often gallery $g$ appears. The conditional probability $a_g(i)=P(Y=i\mid G=g)$ describes how often image $i$ is the answer given this gallery. Write $u_g$ for the uniform distribution within $g$.

\begin{gallerydefinition}[Gallery-only Bayes advantage]\label{def:gallery-advantage}
Given only the gallery, the optimal rule selects a candidate of maximal conditional probability. Top-1 is the probability of ranking the target first. Let $A_{\rm gal}$ be the optimal gallery-only Top-1 and $L$ its gain over chance.
\begin{equation}
\label{eq:gallery-bayes}
 A_{\rm gal}=\sum_g w_g\max_{i\in g} a_g(i),\qquad
 L=A_{\rm gal}-1/K.
\end{equation}
\end{gallerydefinition}
The chance baseline $1/K$ already uses the fact that the answer is among the candidates. Selecting the most central image is a feasible predictor whose population accuracy cannot exceed $A_{\rm gal}$. Thus above-chance centrality accuracy on an enumerated gallery distribution establishes $L>0$. If centrality achieves exactly chance accuracy, other rules may still exploit gallery cues.

\paragraph{Inferring the target from the sampling rule.}
Equal marginal target frequencies can coexist with unequal probabilities within a particular gallery. Let $q_g(i)$ be the probability of generating $g$ from target $i$. For $w_g>0$, Bayes' rule gives $a_g(i)=\pi_iq_g(i)/\sum_{j\in g}\pi_jq_g(j)$.

If only one anchor can generate a gallery under a deterministic nearest-neighbor rule, the rule identifies the target uniquely. If several anchors generate identical observable galleries, we first sum their joint probability masses by target and then select the most likely target. Uniform rotation over all $K$ targets in each record remains uniform after pooling. If labels or order distinguish records, balance must hold separately for each observable gallery.

\begin{galleryprop}[Within-gallery balance and zero leakage]\label{prop:uniformity}
For any finite gallery distribution, $L=0$ if and only if $a_g=u_g$ for every gallery with $w_g>0$. Let $\mathrm{TV}$ denote total variation distance and $V=\mathbb E_g[\mathrm{TV}(a_g,u_g)]$. Then $V/(K-1)\le L\le V$.
\end{galleryprop}

\noindent\textbf{Proof.} For each positive-weight gallery, set $z_i=a_g(i)-1/K$. Since $\sum_i z_i=0$, we have $\max_i z_i\ge0$, with equality exactly when all $z_i=0$. Any randomized gallery-only predictor achieves a convex combination of the $a_g(i)$, maximized at a mode. With $m_g=\max_i z_i$, we have $\mathrm{TV}=\sum_{i:z_i>0}z_i$ and hence $m_g\le\mathrm{TV}\le(K-1)m_g$. Weighting by $w_g$ and summing proves both claims. $\square$

This yields a simple diagnostic. Even with equal target counts across the pool, unequal probabilities in just one positive-probability gallery allow the optimal gallery-only predictor to beat chance.

\paragraph{Visible order and position priors.}
Ordered candidates also reveal positions. Let $J$ be the correct position, $P_J$ its marginal distribution, and $U_K$ the uniform distribution over positions. Indexing $a_G$ by position and applying the entropy chain rule gives
\[
 \begin{aligned}
 \mathbb E[D_{\rm KL}(a_G\|U_K)] &= \log K-H(J\mid G)\\
 &= I(J;G)+D_{\rm KL}(P_J\|U_K).
 \end{aligned}
\]
The first term measures mutual information between the gallery and the answer position. The second measures how far the marginal position distribution departs from uniformity. If the answer always comes first, position alone achieves perfect accuracy. Here $J$ is constant, so mutual information is zero and the second term accounts for the entire discrepancy.

\paragraph{Missing queries.}
Rotating only over available images when a participant lacks one query changes conditional target probabilities. One solution is to exclude the entire participant--gallery combination and rotate uniformly within retained combinations. If the scorer observes participant identity or trial provenance, balance must also hold conditional on this information.
\paragraph{When gallery cues change a comparison.}

How much does anchoring benefit a rule that performs particularly well on frequent within-gallery targets?
\begin{galleryprop}[Score gaps at fixed galleries]\label{prop:score-gap}
Let $d_g(i)\in[-1,1]$ be the difference in Top-1 accuracy between frozen scoring rules $f_1$ and $f_0$ for target $i$ in gallery $g$. Two protocols share gallery weights $w_g$, the conditional query distribution given the target, and equal credit for ties. The anchored protocol assigns targets according to $a_g$, and the balanced protocol uses $u_g$. Denote the respective overall accuracy gaps by $\Delta_a$ and $\Delta_u$. Then
\begin{equation}
\label{eq:decomp}
 \Delta_a-\Delta_u=\sum_g w_g\sum_{i\in g}(a_g(i)-1/K)d_g(i).
\end{equation}
The absolute value of the right-hand side is bounded by $\mathbb E_g[\mathrm{TV}(a_g,u_g)\operatorname{range}_i d_g(i)]$, with the range taken over candidates in each gallery.
\end{galleryprop}
\noindent\textbf{Proof.} Expand both accuracy gaps by gallery and target and subtract term by term to obtain Eq.~\eqref{eq:decomp}. Subtracting the within-gallery minimum from $d_g(i)$ leaves the weighted difference unchanged. The shifted values lie between zero and the within-gallery range. The positive and negative parts of $a_g-u_g$ each have mass equal to the total variation distance. Taking the expectation over galleries gives the bound. $\square$

In Eq.~\eqref{eq:decomp}, an image that receives above-uniform target probability and favors $f_1$ over $f_0$ increases the advantage of $f_1$. A reversal depends on the weighted contributions of all candidates.

\begin{gallerycor}[Strict reversals and matched target frequencies]
The two rules reverse order strictly if and only if $\Delta_a\Delta_u<0$. For example, if $\Delta_u<0$, reversal requires the right-hand side of Eq.~\eqref{eq:decomp} to exceed $-\Delta_u$. If $d_g(i)=b_g+c_i$ and both protocols have the same marginal target frequencies, then $\Delta_a=\Delta_u$.
\end{gallerycor}
The gallery terms $b_g$ cancel because gallery weights agree. Matching marginal target probabilities also cancels the target terms $c_i$. Any remaining change in the gap depends on the interaction between the target and its particular distractors. Even when a model scores images independently, whether the target wins depends on its competitors.

We distinguish three comparisons. A \textbf{scoring-rule reversal} occurs when raw and centrality-augmented scores switch order across protocols. A \textbf{model rank reversal} occurs when two models switch order across protocols. A \textbf{protocol order reversal} occurs when changing the scoring rule changes which protocol gives the same model higher accuracy.

\section{Fixed-gallery counterfactual evaluation}
\label{sec:fixed-gallery}
\paragraph{Protocols.}
In the anchored protocol, Target-Hard, each image is equally likely to serve as the target. Its $K-1$ nearest neighbors by cosine similarity serve as distractors. Balanced-Hard retains exactly the same images, order, and gallery weights. Under Balanced-Hard each candidate becomes the target with probability $1/K$ and receives its own genuine query.

\begin{figure}[!t]
\centering
\includegraphics[width=\linewidth]{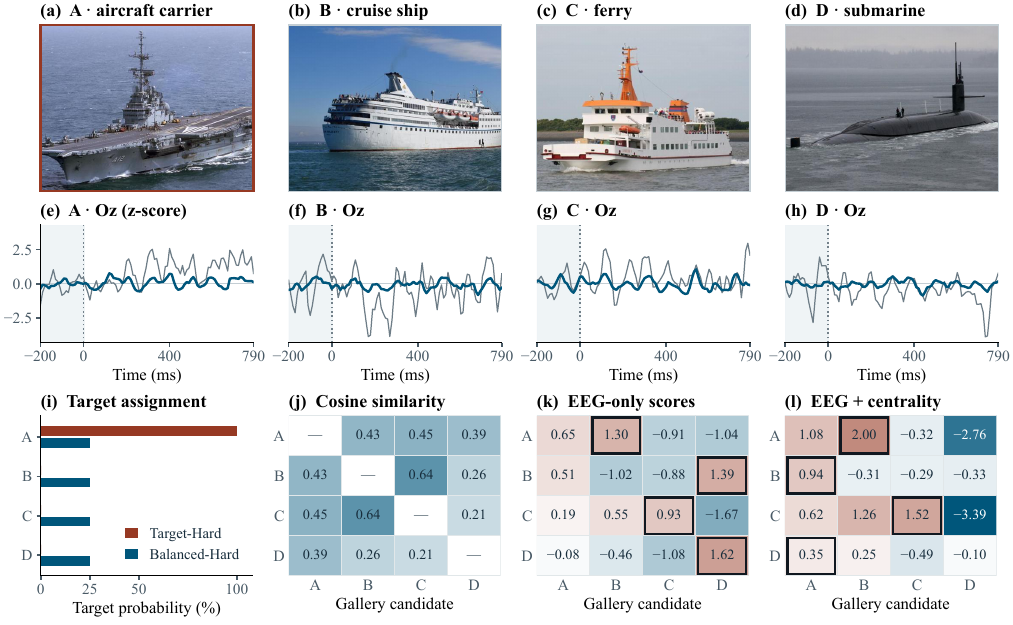}
\caption{A fixed gallery from THINGS-EEG2. (a)--(d) Candidates. (e)--(h) Oz waveforms for S01. Gray shows the first archived query and blue the mean of 24 queries, both standardized against the prestimulus baseline. (i) Target probabilities under Target-Hard and Balanced-Hard. (j) DreamSim cosine similarity. (k)--(l) EEG-only and centrality-augmented scores on a common color scale. Rows index true targets and columns index candidates. Black outlines mark row maxima.}
\label{fig:design}
\end{figure}

The most central image need not be the anchor. In Figure~\ref{fig:design}, the anchor is an aircraft carrier (A), accompanied by a cruise ship (B), a ferry (C), and a submarine (D). Centrality is the off-diagonal row mean in Figure~\ref{fig:design}(j). The cruise ship scores $(0.432+0.640+0.257)/3\approx 0.443$, above the carrier ($0.425$), ferry ($0.435$), and submarine ($0.286$). Centrality always picks the cruise ship. It misses the anchored trial and succeeds only on the cruise ship's EEG query under rotation.

Across all 200 galleries in the shared test pool, centrality achieves $68\%$ and $25\%$ under the two protocols, respectively (Figure~\ref{fig:image}). In Figure~\ref{fig:design}(k)--(l), adding centrality changes the top choice for queries B and D from D to A and leaves the choices for A and C unchanged.

We use three controls to separate the effects of random sampling, finite gallery counts, and candidate similarity. Random samples distractors uniformly without replacement and freezes a finite set of galleries, 16 per target in the main EEG experiments. Uniform $N$-way analytically averages over all possible uniform distractor sets, removing finite gallery sampling noise. Symmetric-Hard maximizes mean within-gallery similarity over a finite support under conditional target balance and uniform marginal target frequencies. It measures how much similarity these two constraints permit. We use DreamSim by default for EEG protocol diagnostics.

\paragraph{Holding galleries and marginal target frequencies fixed.}
Rotation makes frequent neighbors more frequent targets. If these images are easier to decode, average accuracy can change. We compare three controls. Inverse target-count weighting changes both gallery weights and conditional target probabilities. Reweighting only the original nearest-neighbor galleries to match frequencies can concentrate nearly all weight on a few images.

Our primary control reselects neighbor sets using only visual features and candidate identities. On this new support, both protocols share candidates, order, and weights, and assign the same total target probability to each image. This controls for fixed target difficulty and gallery-wide difficulty. By Eq.~\eqref{eq:decomp}, the remaining difference arises from the pairing of targets with particular distractors.

\section{Retaining hard neighbors for every target with \cm}
\label{sec:framework}
Rotation determines who can be the answer within a gallery. Equal testing opportunities across the pool also depend on how often each gallery appears. Even with uniform marginal frequencies, maximizing average similarity as in Symmetric-Hard can repeatedly select certain combinations and omit other targets' neighbors. \cm\ directly constrains the probability that each designated pair appears together.

We first sample a set of $K$ images with probability $p_g$, then give every member equal weight as the target. The second step guarantees $L=0$ by Proposition~\ref{prop:uniformity}. The first controls image frequencies. Write $N=|\mathcal I|$ for the pool size. Equal inclusion probabilities require
\begin{equation}
\label{eq:gallery-frequency}
 \sum_g p_g=1,\quad p_g\ge0,\quad
 \sum_{g\ni i}p_g=K/N\quad (i\in\mathcal I).
\end{equation}
Each image appears with probability $K/N$ and, given inclusion, becomes the target with probability $1/K$. Its marginal target probability is therefore $1/N$. Given target $i$, the conditional probability that image $j\ne i$ serves as a distractor is $x_{ij}=(N/K)\sum_{g\ni i,j}p_g$. We call this probability \emph{neighbor exposure}.

For each target $i$, we select its $K-1$ nearest neighbors separately in DreamSim, DINO-base, and CLIP. For every such $j$, we require $x_{ij}\ge(K-1)/(N-1)$. The right-hand side is the inclusion probability of any distractor under uniform $N$-way. This floor protects every designated pair while we optimize average similarity.

\paragraph{Measuring geometric difficulty.}
The same distractors may pose very different challenges for different targets. Let $r_{ij}^s$ be the percentile rank of the cosine similarity between images $i,j$ in visual space $s$. Weighting by exposure gives the expected similarity of a target to its distractors, which we call its geometric difficulty,
\[
h_i^s=\frac{1}{K-1}\sum_{j\ne i} x_{ij}r_{ij}^s.
\]
We summarize difficulty in three ways. Candidate similarity $S$ is the minimum, over visual spaces, of mean within-gallery similarity. Under conditional balance and uniform marginal target frequencies, this mean in each space equals the average target difficulty $\bar h^s=N^{-1}\sum_i h_i^s$.

An average can hide particularly easy targets. Difficulty disparity $D$ is the largest range $\max_i h_i^s-\min_i h_i^s$ across spaces. The easy-target gap (ETG), denoted by $E$, measures how far the easiest tenth of targets falls below the mean. We take the maximum of $\bar h^s-T_{.1}(h^s)$ across spaces, where $T_{.1}$ averages the easiest 10\% of targets with a fractional contribution from the boundary target as needed.

For nonuniform target frequencies, we compute $S$ using gallery weights and compute $D$ and ETG from difficulties conditional on each target. All three depend only on visual features. Retrieval accuracy also depends on query quality and model representations.

\paragraph{Trading off geometric objectives.}
Maximizing $\min_{i,s}h_i^s$ would focus on the easiest target. Our EEG experiments also account for overall similarity and disparity across targets. For each metric we take the better value from uniform $N$-way and Target-Hard to form thresholds $(S^\star,D^\star,E^\star)$. For eight-way retrieval, we minimize the largest shortfall $\rho$ over gallery weights, where
\begin{equation}
 \rho=\max\{0,S^\star-S,D-D^\star,E-E^\star\}.
\end{equation}
An optimum of $\rho=0$ certifies joint feasibility. Within tolerance of the optimum, we optimize a signed sum that increases $S$ and decreases $D,E$. For the shared 200-image pool, the support combines explicit neighbor sets with an analytic uniform component. For ORHA, we enumerate all sets within each fold. We linearize the lower-tail mean with a threshold and positive parts \citep{rockafellar2000} and solve linear subproblems through SciPy's HiGHS interface \citep{virtanen2020scipy,huangfu2018highs}.

In four-way retrieval, the shared pool meets all three thresholds. To spread exposure across the remaining pairs, we minimize $\sum_{i\ne j}(x_{ij}-(K-1)/(N-1))^2$ with Frank--Wolfe and exact line search \citep{frank1956quadratic,jaggi2013frankwolfe}. Four-way ORHA cannot meet all three thresholds. We maximize $S$ under fixed upper bounds on $D,E$, then smooth exposure within the optimality tolerance (Section~\ref{sec:orha-frontier}). For transfer to 1,000-image pools, we prioritize minimizing ETG under a lower bound on $S$ and an upper bound on $D$ (Section~\ref{sec:coverage-transfer}). Every setting retains conditional balance, uniform marginal target frequencies, and the exposure floor.

\paragraph{Checking frequency and coverage.}
Since $\sum_{g\ni i}p_g=K/N$ and the target probability is $1/N$, the probabilities that image $i$ appears as a candidate and as a distractor are $K/N$ and $(K-1)/N$, respectively. Dividing by the corresponding counts $K$ and $K-1$ yields uniform distributions. We define marginal frequency bias as the maximum total variation distance from uniformity across target, candidate, and distractor distributions.

We measure hard-negative coverage over directed image pairs. In each space, we compute the fraction of designated pairs meeting the exposure floor, then take the minimum across spaces. At 100\% coverage, every target has sufficient exposure to every designated neighbor across the full test distribution. An individual trial need only contain a subset.

\paragraph{From visual features to frozen galleries.}
We identify neighbors from visual features and generate candidate sets, enumerating small pools. The solver weights explicit sets and an analytic uniform component, checks geometric thresholds, and applies the secondary objective for the setting. We verify probability, frequency, and coverage residuals before freezing candidate IDs, target weights, the uniform component, and hashes. Queries enter scoring only after this step. Appendix~\ref{app:design} gives the linearization and solver details.

With $M$ explicit sets and $F$ visual spaces, the problem has $M+1$ gallery weight variables and $O(FN)$ auxiliary variables per fold. Each explicit gallery involves only $O(K^2)$ pairs and admits sparse storage. Full enumeration requires $M=\binom NK$ sets. Large pools therefore call for restricted supports or a pricing algorithm to find improving sets.

Evaluation cost includes query encoding and gallery scoring. We encode each query once and reuse frozen scores across positive-weight galleries containing its target. Full-pool ranks and tie counts give the uniform component analytically. Equal query budgets can therefore entail different numbers of candidate scores.

\section{Experimental setup}
\label{sec:experiments}
\subsection{Data, scoring, and statistical inference}
Each query is an EEG recording from a participant viewing a photograph. In our main experiments, we evaluate four- and eight-way retrieval on single trials. We also examine the effect of averaging four trials and report full-gallery accuracy. Appendix~\ref{app:eeg} describes preprocessing and stimulus-locked scalp potentials (Figure~\ref{fig:scalp-erp}).
THINGS-EEG2 \citep{gifford2022} and Alljoined-1.6M \citep{xu2025,alljoinednemar} each contribute 10 participants and share 200 official test images from THINGS \citep{hebart2019things,hebart2023thingsdata}. The EEG recordings are independent. We count the shared gallery-only results once and abbreviate Alljoined-1.6M as Alljoined. ORHA \citep{haupt2024,orhaopenneuro} contributes 41 participants and four disjoint test folds of 16 images each.

We compare scoring rules using our implementation of NEAR + DreamSim \citep{near2026,fu2023dreamsim}. Within each gallery, we standardize raw scores and centrality separately and add them with fixed $1{:}1$ weights. Both rules use the same frozen model. Unless stated otherwise, we average results across training seeds and test folds within each participant, hold galleries fixed, and draw 12,000 paired bootstrap samples at the participant level \citep{efron1979bootstrap,field2007cluster}. Intervals reflect between-participant variation conditional on the stimulus pool. Pairwise model intervals are descriptive and unadjusted for multiple comparisons.

\subsection{Training splits and frozen models}

For each cohort, we train eight models on EEG from 17 posterior channels sampled at 100 Hz and select the training epoch by mean reciprocal rank (MRR) on unseen validation images. We report training seeds 20261123 and 20261124 for the archived runs and 20000023 and 20000024 for a separate experiment.

For THINGS-EEG2, we retain the fixed concept split and the multivariate noise normalization (MVNN) settings of the release-derived inputs. We fix 24 test draws per participant, allowing trial reuse across draws. Each of the 10 Alljoined participants contributes four EEG queries per official test image. In each ORHA fold, we fit on the first four acquisition rounds of 32 images, select checkpoints on rounds 5--6 of 16 validation images, and test on rounds 7--8 of 16 held-out images. The four folds cover 64 test photographs. We aggregate repeated measurements within participants.

We withhold the test galleries when training the base models. After selecting a checkpoint, we score each query--image pair independently and reuse these scores across protocols. The centrality intervention and the learned reranker explicitly use within-gallery relations. We fit the reranker on disjoint images. For the application in Section~\ref{sec:decoder-application}, we select hyperparameters separately for each protocol using validation data.

We evaluate NeuroBridge, AlignVis, ViEEG, UBP, and the retrieval branch of AVDE. To adapt EEGNet, ShallowConvNet, and DeepConvNet for retrieval, we replace their classification heads with retrieval projections. Appendix~\ref{app:eeg} describes the visual features, original implementations, and our adaptations for all eight models.

\section{Experiments on gallery cues and evaluation design}

\subsection{RQ1. Can the gallery alone predict the target?}
\label{sec:rq-leakage}
We remove the query and compare two predictors on identical galleries. How often does the most central candidate win? How much better can an optimal observer do with knowledge of the sampling rule?
\begin{figure}[!htbp]
\centering
\includegraphics[width=\linewidth]{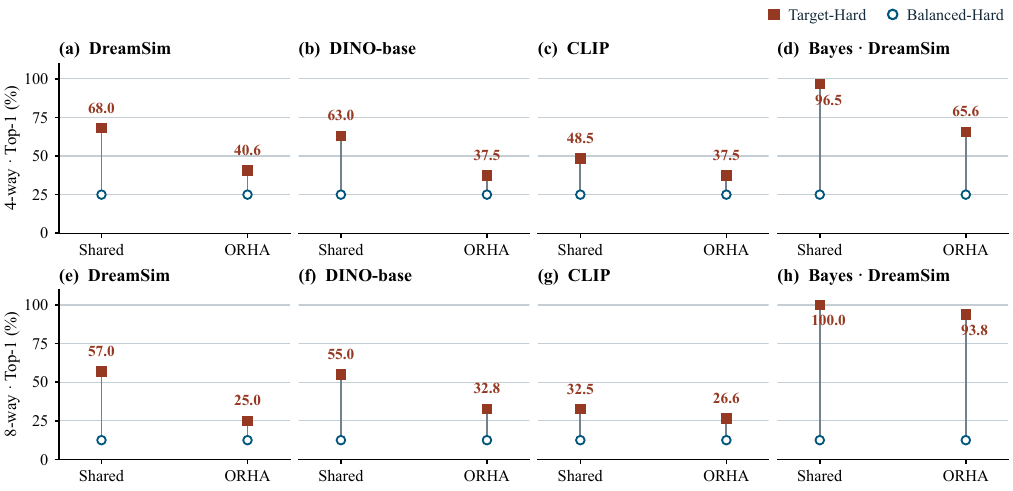}
\caption{Gallery-only prediction across visual spaces. Rows show four- and eight-way retrieval. The first three columns use mean cosine centrality in the construction space. The fourth gives Bayes Top-1 under the DreamSim sampling rule after merging identical galleries. Lines connect target assignments for the same pool and candidate count. The shared 200-image pool appears once.}
\label{fig:image}
\end{figure}
In eight-way Target-Hard, DreamSim centrality achieves $57.00\%$ on the 200 images shared by THINGS-EEG2 and Alljoined and $25.00\%$ on ORHA. Both exceed chance. After merging identical galleries, the Bayes predictor achieves $100\%$ and $93.75\%$, respectively. Centrality therefore captures only part of the available information. Uniform rotation on fixed galleries returns both predictors to $12.50\%$ in each pool (Figure~\ref{fig:image}). Galleries built with DINO-base or CLIP show the same return to chance (Table~\ref{tab:spaces}).

\begin{table}[H]\centering
\caption{Eight-way gallery-only centrality. Entries give Top-1 (\%) from Target-Hard to Balanced-Hard.}
\label{tab:spaces}
\begin{tabular}{lccc}\toprule
Pool & DreamSim & DINO-base & CLIP\\\midrule
Shared 200 images & $57.00\to12.50$ & $55.00\to12.50$ & $32.50\to12.50$\\
ORHA, four folds & $25.00\to12.50$ & $32.81\to12.50$ & $26.56\to12.50$\\
\bottomrule\end{tabular}
\end{table}

\paragraph{Semantic clusters and category retrieval.}
Even cluster-based sampling can reveal the target. We construct balanced clusters of 192 images from the shared pool and 64 from ORHA and simulate eight-way trials. When the within-cluster distractor fraction is 25\%, rounded to an integer count, an observer who knows the clusters and sampling rule attains Bayes Top-1 of approximately $33.2\%$ and $31.3\%$, respectively. Sampling all candidates from one cluster restores $12.5\%$.

We also test three-way coarse-category retrieval using EEG for unseen ORHA photographs and centrality computed from category centroids. Target rotation reduces DreamSim gallery-only accuracy from $62.50\%$ to $33.33\%$ and shuffled-EEG accuracy with centrality from $46.72\%$ to $33.33\%$. For both DINO and CLIP, gallery-only accuracy falls from $37.50\%$ to $33.33\%$. This task shares participants and trials with photograph retrieval.

\subsubsection{Auditing existing retrieval benchmarks}
\label{sec:external-benchmark-audit}
We tailor the audit to the information each benchmark releases. For EVD-Bench, we reconstruct galleries from the published neighbor selection rule and compute the Bayes ceiling. For GeneCIS, we measure centrality accuracy directly on the official candidate sets.

\paragraph{EVD-Bench Hard-10.}
We reconstruct Hard-10 using Appendix E.4 of the EVD-Bench preprint \citep{yu2026evdbench}. For each official THINGS-EEG2 test image, we select the nine nearest neighbors in DINOv2 ViT-B/14 and sort by image ID. The 200 anchors generate distinct galleries. An observer who knows this rule can recover every anchor, giving 100\% Bayes Top-1. Mean cosine centrality alone reaches 85.00\%, against 10.00\% by chance.

We obtain Balanced-10 by rotating targets with their genuine EEG while holding candidates, order, and gallery weights fixed. Gallery-only accuracy returns to 10.00\%. Rotation changes marginal target frequencies, with total variation distance $0.172$ between the two target distributions.

To measure how centrality affects EEG retrieval, we train NICE on a reconstructed concept split using the original implementation and the EVD-Bench training budget \citep{song2024}. For each participant (S01--S03), we train for 200 epochs with each of three seeds (0, 1, 2) and score 16,000 single trials. Adding equally weighted centrality after within-gallery standardization improves Hard-10 and reduces Balanced-10 accuracy in all nine runs (Table~\ref{tab:external-benchmark-audit}).

We treat the three participants as independent units, averaging results over seeds within each participant before paired resampling. A two-sided exact sign test for the difference in centrality gains gives $p=0.25$. On a second reconstructed split with seed 0, all three participants again exhibit a scoring-rule reversal. Mean gains are $+56.95$ and $-7.23$ percentage points (pp), respectively.

\begin{figure}[!htbp]
\centering
\includegraphics[width=\linewidth]{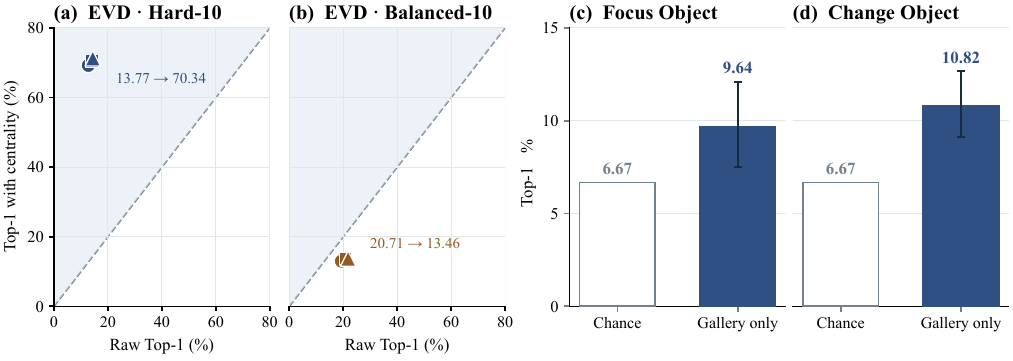}
\caption{Audits of public benchmarks. (a)--(b) Reconstructed EVD-Bench Hard-10 and fixed-gallery Balanced-10. Circles, squares, and triangles denote three-seed means for S01, S02, and S03. Numbers are cohort means. Points above the diagonal indicate higher Top-1 with centrality. (c)--(d) Chance and gallery-only centrality on the official GeneCIS object tasks, with 95\% intervals from resampling 218 reference images.}
\label{fig:public-benchmark-audit}
\end{figure}

\paragraph{Official GeneCIS galleries.}
We retain the official GeneCIS candidate sets and remove answer-position cues \citep{vaze2023genecis}. Attribute tasks use VAW crops from Visual Genome, and object tasks use COCO \citep{pham2021vaw,krishna2017vg,lin2014coco}. Gallery centrality beats chance by 2.98 pp on Focus Object and 4.15 pp on Change Object. The respective 95\% intervals from resampling reference images are $[0.81,5.44]$ and $[2.43,6.01]$ (Figure~\ref{fig:public-benchmark-audit}). Centrality falls below chance on Focus Attribute. The interval for the difference from chance on Change Attribute includes zero. The gallery generation probabilities are unknown, so we report directly measurable accuracies.

The benefit of adding centrality depends on how closely the centrality ranking aligns with the model's original ranking. We replay scores using the CLIP ViT-B/16 and CC3M-trained Combiner checkpoints released for GeneCIS \citep{vaze2023genecis,radford2021clip,sharma2018cc,baldrati2022combiner} and draw the GeneCIS fusion results in Table~\ref{tab:external-benchmark-audit} from a separate evaluation.

\begingroup
\setlength{\intextsep}{6pt}
\begin{table}[H]
\centering\small
\caption{Gallery leakage on public benchmarks. Gallery-only uses centrality. Bayes uses the known generation rule. $\Delta$ reports the Top-1 change after adding centrality (pp, paired 95\% intervals). Other accuracies are percentages. We train NICE-BASE on a reconstructed split.}
\label{tab:external-benchmark-audit}
% EVD-Bench: evd_nice_multisubject_20261126/summary/cohort.json (E22).
% GeneCIS gallery-only and exact EVD-Bench gallery priors: external_retrieval_audit_20261126/results.csv (E19).
% GeneCIS model estimates and intervals: author-provided external results (E21).
\begin{adjustbox}{max width=\linewidth}
\begin{tabular}{@{}llrrrrrl@{}}
\toprule
Benchmark & Model & Chance & Gallery-only & Bayes & Raw & +Prior & $\Delta$ (95\% CI)\\
\midrule
EVD-Bench Hard-10 & NICE-BASE & 10.00 & \textbf{85.00} & \textbf{100.00} & 13.77 & 70.34 & $+56.57\;[56.37,56.87]$ \\
EVD-Bench Balanced-10 & NICE-BASE & 10.00 & 10.00 & 10.00 & 20.71 & 13.46 & $-7.25\;[-8.10,-6.36]$ \\
\midrule
GeneCIS Focus Object & Combiner & 6.67 & \textbf{9.64} & N/A & 14.95 & 16.63 & $+1.68\;[-1.24,4.44]$ \\
GeneCIS Change Object & Combiner & 6.67 & \textbf{10.82} & N/A & 16.79 & 18.01 & $+1.22\;[-1.17,3.66]$ \\
\bottomrule
\end{tabular}
\end{adjustbox}

\end{table}
\endgroup

\subsection{RQ2. Can target reassignment reverse the order of scoring rules?}
\label{sec:rq-scoring}
For the same decoder, the benefit of centrality depends on which candidates become targets more often. We freeze NEAR + DreamSim query--image scores and toggle only the centrality term. Shuffling EEG breaks query--target pairing. Matching marginal frequencies controls how often each image is the target.
\begin{figure}[!htbp]
\centering
\includegraphics[width=\linewidth]{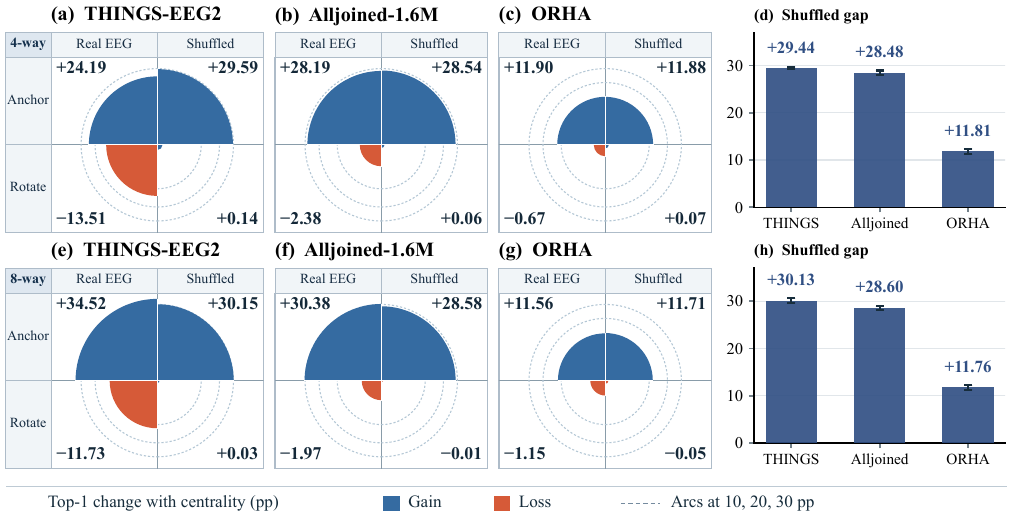}
\caption{Change in Top-1 after adding centrality (pp) in four-way (top) and eight-way (bottom) retrieval. In the first three columns, sector area encodes the absolute change, blue indicates a gain, and orange-red indicates a loss. The last column shows the difference in gains (anchored minus rotated) for shuffled EEG, with paired participant-level 95\% intervals. Both conditions use the same galleries and archived training seed (20261123). We permute bundles of trials by photograph 32 times per participant. Table~\ref{tab:reversal} pools both seeds for genuine queries.}
\label{fig:flip}
\end{figure}

All three EEG cohorts exhibit scoring-rule reversals. In eight-way retrieval, adding centrality increases Target-Hard Top-1 by $11.50$--$34.79$ pp and decreases Balanced-Hard Top-1 by $1.06$--$11.72$ pp. All six paired intervals exclude zero after averaging over seeds (Table~\ref{tab:reversal}). Four-way retrieval shows the same direction in all three cohorts and on two additional 480-image splits.

\begin{table}[H]\centering
\caption{Scoring-rule reversals at fixed galleries. Entries show Top-1 changes relative to raw scores after adding centrality (pp), with paired participant-level 95\% intervals.}\label{tab:reversal}
\adjustbox{max width=\linewidth}{\begin{tabular}{lrrr}\toprule
Cohort & $K$ & Target-Hard & Balanced-Hard\\\midrule
THINGS-EEG2 & 4 & +24.35 [+23.83, +24.85] & -13.56 [-14.63, -12.54] \\
THINGS-EEG2 & 8 & +34.79 [+34.25, +35.44] & -11.72 [-12.83, -10.67] \\
Alljoined-1.6M & 4 & +28.01 [+27.12, +28.97] & -2.42 [-3.90, -1.04] \\
Alljoined-1.6M & 8 & +30.52 [+29.34, +31.62] & -1.80 [-2.93, -0.76] \\
ORHA & 4 & +11.99 [+11.29, +12.71] & -0.74 [-1.18, -0.32] \\
ORHA & 8 & +11.50 [+10.82, +12.20] & -1.06 [-1.41, -0.72] \\
\bottomrule

\end{tabular}}
\end{table}

\paragraph{Additional held-out pools and full galleries.}
In the additional 480-image pools, four-way gains on THINGS-EEG2 change from $+14.28$ pp under anchoring to $-10.39$ pp under rotation. Intervals from reweighting participants and anchors are $[10.94,17.52]$ and $[-11.69,-9.14]$. The corresponding Alljoined gains are $+17.14$ and $-1.92$ pp, with intervals $[14.98,19.18]$ and $[-3.04,-0.84]$. Here Alljoined uses participant-specific held-out pools, whereas its official test pool is shared.

When all images appear together, the target cannot affect gallery membership. For example, both protocols coincide when all 16 ORHA images in a fold appear with equal target weights. Averaging four trials instead of using a single trial raises full-gallery NEAR Top-1 from $5.09\%$ to $12.55\%$ on 200 THINGS-EEG2 images, from $1.01\%$ to $1.50\%$ on 200 Alljoined images, and from $7.49\%$ to $7.98\%$ on 16 ORHA images.

\paragraph{Independent template scores and different visual spaces.}
The gap persists under template scoring. With centrality added to template scores, the eight-way protocols differ by $28.40$ pp on THINGS-EEG2 and $27.36$ pp on Alljoined.
We also construct four-way galleries with DreamSim and compute centrality with DINO. The EEG coverage criterion retains 10, 9, and 41 participants in THINGS-EEG2, Alljoined, and ORHA, respectively. Gallery-only centrality achieves 66.45\%, 64.69\%, and 46.88\% under anchoring and 25\% throughout under rotation. Combining centrality with template EEG scores favors anchoring by 23.13, 18.80, and 16.32 pp, with paired participant and image intervals of $[16.95,29.26]$, $[13.16,24.41]$, and $[9.88,23.15]$.

\begin{table}[H]\centering
\caption{Single-trial Top-1 (\%) for NEAR + DreamSim. Arrows run from raw to centrality-augmented scores.}\label{tab:near}
\adjustbox{max width=\linewidth}{\begin{tabular}{lccccc}\toprule
Dataset & $K$ & Random & Target-Hard & Balanced-Hard & Symmetric-Hard\\\midrule
THINGS-EEG2 & 4 & \(58.62\to 41.99\) & \(\boldsymbol{44.92\to 69.27}\) & \(49.47\to 35.91\) & \(48.10\to 36.68\) \\
THINGS-EEG2 & 8 & \(41.44\to 28.45\) & \(\boldsymbol{27.91\to 62.70}\) & \(34.44\to 22.72\) & \(34.49\to 23.33\) \\
Alljoined-1.6M & 4 & \(32.31\to 28.65\) & \(\boldsymbol{26.56\to 54.57}\) & \(29.91\to 27.48\) & \(29.96\to 27.42\) \\
Alljoined-1.6M & 8 & \(17.89\to 15.67\) & \(\boldsymbol{12.65\to 43.17}\) & \(16.35\to 14.55\) & \(16.39\to 14.78\) \\
ORHA & 4 & \(28.00\to 25.37\) & \(\boldsymbol{22.47\to 34.45}\) & \(26.00\to 25.25\) & \(25.29\to 25.07\) \\
ORHA & 8 & \(14.80\to 13.33\) & \(\boldsymbol{11.18\to 22.68}\) & \(14.57\to 13.51\) & \(13.94\to 13.11\) \\
\bottomrule

\end{tabular}}
\end{table}

Only Target-Hard benefits from centrality across all three cohorts and both candidate counts. Top-1 declines for Random, Balanced-Hard, and Symmetric-Hard (Table~\ref{tab:near}).

\subsubsection{How much of the centrality gain survives EEG shuffling?}
Within each participant, we permute bundles of EEG scores across image identities 32 times, keeping all trials of an image together. This preserves the scores and participant identities while breaking the original pairing. In eight-way Target-Hard, raw Top-1 is $9.24\%$, $9.69\%$, and $9.86\%$ on THINGS-EEG2, Alljoined, and ORHA, respectively. Adding centrality raises accuracy to $39.40\%$, $38.28\%$, and $21.57\%$. The corresponding Balanced-Hard scores are $12.27\%$, $12.49\%$, and $12.48\%$. Centrality improves anchored accuracy even in the presence of variation from mismatched EEG (Figure~\ref{fig:flip}).

The eight frozen models show the same pattern. With genuine queries, eight-way anchored gains range from 25.46 to 34.15, 26.05 to 31.74, and 10.46 to 12.22 pp across the three cohorts, respectively. Balanced gains fall in $[-13.44,-0.18]$, $[-2.31,0.00]$, and $[-1.76,+0.04]$ pp. Using the first seed and 32 shared permutations, centrality-augmented accuracy with shuffled EEG ranges from 35.67 to 39.00\%, 37.37 to 39.02\%, and 20.56 to 22.02\% under anchoring. Under balance, all models score near chance (12.35--12.53\%).

\subsubsection{Matching galleries and marginal target frequencies}
Rotation changes the weight of each test image. In eight-way Balanced-Hard, the total variation distance of the marginal target distribution from uniformity is $0.241$ for the shared pool and $0.158$ for ORHA. Even after matching galleries and target frequencies, centrality gains remain larger under anchoring. Differences in gains are $32.22$, $22.01$, and $1.11$ pp for THINGS-EEG2, Alljoined, and ORHA, with 95\% intervals $[31.30,33.23]$, $[20.84,23.15]$, and $[0.92,1.29]$.

ORHA illustrates why a difference in gains can coexist with a small gain on either protocol. Centrality raises anchored Top-1 by only $0.26$ pp, with an interval spanning zero. Centrality alone scores $12.50\%$ under both protocols. The gains can still differ because the distractors paired with each target affect the ranking under fusion.

In matched four-way retrieval, differences in gains are $40.49$, $33.49$, and $9.63$ pp, with intervals $[39.74,41.24]$, $[32.53,34.51]$, and $[9.10,10.16]$. Reweighting the original galleries alone reduces the effective target count to 4.83 in the shared pool and 4 per ORHA fold. Reselecting candidate sets retains all targets.

\subsection{RQ3. Can rerankers learn gallery cues, and do frozen models change rank?}
\label{sec:rq-rank}
The preceding intervention adds centrality directly. We now test whether a reranker with access to candidate similarities learns weights that transfer across protocols. For frozen models scoring candidates independently, we ask whether changing only the pairing of queries and galleries can alter relative ranks.

\subsubsection{Training a reranker on candidate similarities}
\begin{figure}[H]
\centering
\includegraphics[width=\linewidth]{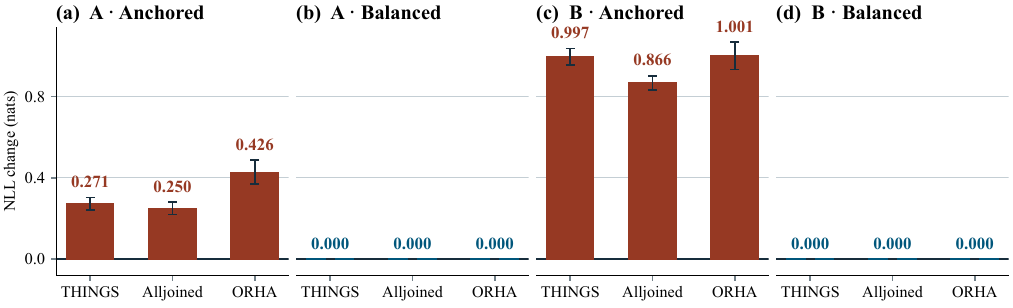}
\caption{Change in negative log-likelihood on balanced tests relative to temperature-calibrated EEG-only scoring. Solid bars denote anchored training and pale bars balanced training. Image splits A and B share participants. Intervals (95\%) reweight participants and available images.}
\label{fig:learned}
\end{figure}
We give a linear softmax reranker the standardized EEG matching score and three sorted within-gallery similarities. In each cohort, we split the images into disjoint sets for template regression, reranker fitting, and final evaluation. We fit the reranker on the other two cohorts when testing a given cohort, synchronizing shared photograph identities across splits. Both training conditions use the same galleries and differ only in target assignment. For the EEG-only control, we fit the temperature on balanced data. Both image splits use the same participants.

Weights learned under anchoring reduce the probability assigned to the correct target in balanced evaluation. Relative to the temperature-calibrated EEG-only control, Target-Hard training increases negative log-likelihood (NLL) by $0.250$--$1.001$ across all six conditions (Figure~\ref{fig:learned}, Table~\ref{tab:learned}). This corresponds to a lower geometric mean probability for the true target. Under Balanced-Hard training, all three similarity coefficients in each of the six fits have magnitude below $0.014$. Some Top-1 difference intervals include zero. Lower target probability can leave the top-ranked image unchanged.

\begin{table}[H]\centering
\caption{Increase in NLL (natural logarithms) for a Target-Hard-trained reranker tested on Balanced-Hard relative to a temperature-calibrated EEG-only model. Intervals (95\%) reweight participants and available targets.}
\label{tab:learned}
\begin{tabular}{lcc}\toprule
Dataset & Image split A & Image split B\\\midrule
THINGS-EEG2 & +0.271 [+0.240, +0.304] & +0.997 [+0.957, +1.037] \\
Alljoined-1.6M & +0.250 [+0.220, +0.281] & +0.866 [+0.832, +0.904] \\
ORHA & +0.426 [+0.371, +0.489] & +1.001 [+0.933, +1.068] \\
\bottomrule

\end{tabular}
\end{table}

\subsubsection{Sensitivity of frozen model rankings}
Eight models yield 28 pairs. We rank them by raw Top-1 and measure agreement with tie-adjusted Kendall $\tau_b$ \citep{kendall1945ties}. In eight-way DreamSim retrieval, $\tau_b$ is 0.929 on THINGS-EEG2 and 0.500 on both Alljoined and ORHA, with seven pairwise point-estimate reversals in each of the latter cohorts. On ORHA, for example, the Top-1 gap between AVDE and ShallowConvNet changes from $-1.10$ to $+0.60$ pp.

Matching marginal target frequencies raises $\tau_b$ to 0.714 for Alljoined and 1.000 for ORHA. Matching also replaces some candidate sets, so the change reflects both target frequencies and gallery geometry.

\begin{table}[H]\centering
\caption{Kendall $\tau_b$ between Target-Hard and Balanced-Hard rankings of eight models. Each cell gives four-way followed by eight-way agreement.}
\label{tab:model-ranks}
\begin{tabular}{lccc}\toprule
Dataset & DreamSim & DINO-base & CLIP\\\midrule
THINGS-EEG2 & $1.000/0.929$ & $1.000/1.000$ & $1.000/0.929$\\
Alljoined-1.6M & $0.571/0.500$ & $0.714/0.643$ & $0.571/0.571$\\
ORHA & $0.500/0.500$ & $0.357/0.643$ & $0.643/0.357$\\
\bottomrule\end{tabular}
\end{table}

\begin{figure}[H]\centering
\includegraphics[width=\linewidth]{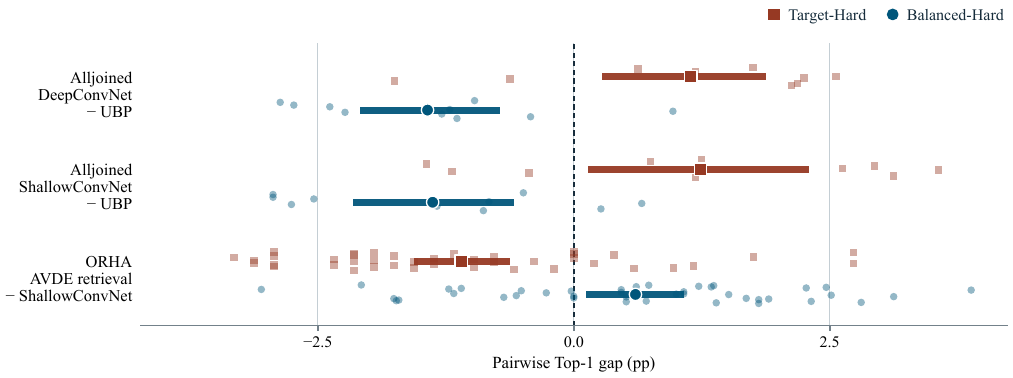}
\caption{Rank reversals for independent candidate scorers in eight-way DreamSim retrieval. We show pairs whose two protocol-specific intervals exclude zero in opposite directions. Light points show within-participant Top-1 differences, dark markers show cohort means, and bands show paired 95\% intervals. Squares denote Target-Hard and circles Balanced-Hard. Intervals are unadjusted for multiple comparisons. Table~\ref{tab:model-panel} reports the complete set of model scores.}
\label{fig:paired-models}
\end{figure}

The construction space affects which pairs reverse (Table~\ref{tab:model-ranks}). In eight-way Alljoined with DreamSim, DeepConvNet and ShallowConvNet each reverse order relative to UBP. For each pair, the two intervals lie on opposite sides of zero. On ORHA, AVDE and ShallowConvNet show this pattern with both DreamSim and CLIP (Figure~\ref{fig:paired-models}). These pairwise intervals are unadjusted for multiple comparisons. The frozen models in text and speech retrieval retain their order (Section~\ref{sec:crossmodal}).

Appendix~\ref{app:eeg} reports single-trial and four-trial results for every model. Table~\ref{tab:model-panel} lists the single-trial accuracies underlying these rankings.

\subsection{RQ4. How can we retain hard negatives after eliminating leakage?}
\label{sec:rq-geometry}
Rotation brings all gallery-only rules to chance. Balanced trials may still be easy if candidates look very different or only a few targets repeatedly encounter similar distractors. Symmetric-Hard optimizes within-gallery similarity directly. \cm\ additionally guarantees exposure to designated neighbors for each target.
\subsubsection{How much similarity can balanced galleries retain?}

Across three datasets and three construction spaces, Symmetric-Hard yields chance gallery-only accuracy (25.00\% and 12.50\%) and higher similarity than Random. In four-way DreamSim retrieval, mean within-gallery cosine similarity is 0.379 on the shared pool and 0.357 on ORHA, compared with 0.180 and 0.195 for Random. In eight-way retrieval, similarity rises from 0.181 and 0.185 under Random to 0.308 and 0.241. Target-Hard gives 0.341 and 0.239. Optimizing similarity also reduces ORHA Top-1 in two template regression experiments with unseen images. Table~\ref{tab:near} gives NEAR results.

\subsubsection{Coverage, similarity, and estimation error}

We use eight metrics to quantify leakage ($L$), image exposure (marginal frequency bias and hard-negative coverage), visual geometry ($S,D,\mathrm{ETG}$), and two sources of sampling error. Sampling only some galleries creates gallery sampling error even for fixed queries. Exact integration over galleries removes this term. Budget-constrained evaluation error (BEE) also includes query sampling variation. In our main EEG comparison, we sample four participants and eight single-trial queries per participant. We compute the root mean squared error relative to each model's full-protocol Top-1 and average equally across the eight models.

For each metric in Table~\ref{tab:framework}, we use the better of uniform $N$-way and Target-Hard as the reference. In eight-way retrieval, \cm\ matches or exceeds every reference across all three cohorts. We evaluate BEE only after freezing the galleries. It falls in all three cohorts, including a drop from 5.048 to 4.846 pp on THINGS-EEG2.

In four-way retrieval, the shared pool still meets all eight criteria and ORHA meets six. ORHA falls short on similarity and estimation error. Its $S$ is 0.73260 versus 0.74630 for Target-Hard, and BEE is 4.660 pp versus 4.505 for uniform $N$-way. We examine query variation and geometric constraints separately below.

\begin{table}[H]\centering
\caption{Eight metrics for \cm, uniform $N$-way, and Target-Hard on identical pools with equal query budgets for BEE. Leakage $L$, gallery sampling error, and BEE are in pp. Bias and coverage are percentages. The normalized geometric metrics are $S,D,E$, with $E$ denoting ETG.}\label{tab:framework}
\adjustbox{max width=\linewidth}{\begin{tabular}{rllrrrrrrrr}\toprule
$K$ & Cohort & Protocol & $L\downarrow$ & $S\uparrow$ & $D\downarrow$ & Bias$\downarrow$ & Gallery error$\downarrow$ & BEE$\downarrow$ & Coverage$\uparrow$ & $E\downarrow$\\\midrule
4 & THINGS-EEG2 & Uniform $N$-way & 0.00 & 0.50000 & 0.73571 & 0.00 & 0.00 & 5.150 & 100.00 & 0.33227 \\
4 & THINGS-EEG2 & Target-Hard & 71.50 & 0.76756 & 0.91080 & 31.50 & 0.00 & 7.057 & 27.33 & 0.45155 \\
4 & THINGS-EEG2 & Coverage-maximin & 0.00 & 0.76756 & 0.73066 & 0.00 & 0.00 & 4.943 & 100.00 & 0.32930 \\
4 & Alljoined-1.6M & Uniform $N$-way & 0.00 & 0.50000 & 0.73571 & 0.00 & 0.00 & 4.540 & 100.00 & 0.33227 \\
4 & Alljoined-1.6M & Target-Hard & 71.50 & 0.76756 & 0.91080 & 31.50 & 0.00 & 6.067 & 27.33 & 0.45155 \\
4 & Alljoined-1.6M & Coverage-maximin & 0.00 & 0.76756 & 0.73066 & 0.00 & 0.00 & 4.353 & 100.00 & 0.32930 \\
4 & ORHA & Uniform $N$-way & 0.00 & 0.50000 & 0.47493 & 0.00 & 0.00 & 4.505 & 100.00 & 0.26780 \\
4 & ORHA & Target-Hard & 40.62 & 0.74630 & 0.59524 & 19.27 & 0.00 & 5.622 & 67.19 & 0.34677 \\
4 & ORHA & Coverage-maximin & 0.00 & 0.73260 & 0.47493 & 0.00 & 0.00 & 4.660 & 100.00 & 0.26780 \\
8 & THINGS-EEG2 & Uniform $N$-way & 0.00 & 0.50000 & 0.73571 & 0.00 & 0.00 & 5.048 & 100.00 & 0.33227 \\
8 & THINGS-EEG2 & Target-Hard & 87.50 & 0.68858 & 0.88956 & 27.50 & 0.00 & 5.823 & 30.00 & 0.42817 \\
8 & THINGS-EEG2 & Coverage-maximin & 0.00 & 0.68858 & 0.54117 & 0.00 & 0.00 & 4.846 & 100.00 & 0.28284 \\
8 & Alljoined-1.6M & Uniform $N$-way & 0.00 & 0.50000 & 0.73571 & 0.00 & 0.00 & 3.740 & 100.00 & 0.33227 \\
8 & Alljoined-1.6M & Target-Hard & 87.50 & 0.68858 & 0.88956 & 27.50 & 0.00 & 4.428 & 30.00 & 0.42817 \\
8 & Alljoined-1.6M & Coverage-maximin & 0.00 & 0.68858 & 0.54117 & 0.00 & 0.00 & 3.691 & 100.00 & 0.28284 \\
8 & ORHA & Uniform $N$-way & 0.00 & 0.50000 & 0.47493 & 0.00 & 0.00 & 3.855 & 100.00 & 0.26780 \\
8 & ORHA & Target-Hard & 81.25 & 0.53735 & 0.52281 & 18.08 & 0.00 & 4.218 & 58.71 & 0.30021 \\
8 & ORHA & Coverage-maximin & 0.00 & 0.53735 & 0.45583 & 0.00 & 0.00 & 3.790 & 100.00 & 0.26622 \\
\bottomrule

\end{tabular}}
\end{table}

\subsubsection{Sources of error under a finite query budget}

Repeated presentations of a photograph elicit different EEG responses. We decompose query sampling variance into participant, target, and within-image trial components (Appendix~\ref{app:design}). Under four-way \cm, trial variation accounts for $63.2\%,53.1\%,56.1\%$ of error variance for THINGS-EEG2, Alljoined, and ORHA, respectively. This component accounts for over half the variance in each cohort even with fixed galleries.

To reduce sampling variation, we stratify by visual difficulty. Each participant draws one target per stratum, with different participants assigned distinct targets in the same stratum. We weight by stratum size. In the same cohort order, complementary stratification yields BEE of $4.879$, $4.347$, and $4.534$ pp for \cm\ and $5.079$, $4.530$, and $4.380$ for uniform $N$-way. \cm\ reduces error for the first two cohorts. Uniform $N$-way retains lower error for ORHA.

We also estimate control variates on independent participants and compare calibrated BEE on matched evaluation subsets. Switching from uniform $N$-way to \cm\ reduces error from $5.026$ to $4.833$ pp on THINGS-EEG2 and from $4.930$ to $4.749$ on Alljoined, and increases it from $4.207$ to $4.368$ on ORHA. Each sampling scheme uses its own control. Independent calibration and complementary stratification agree in direction.

\subsubsection{The feasibility boundary for four-way ORHA}
\label{sec:orha-frontier}
\begin{figure}[H]
\centering
\includegraphics[width=\linewidth]{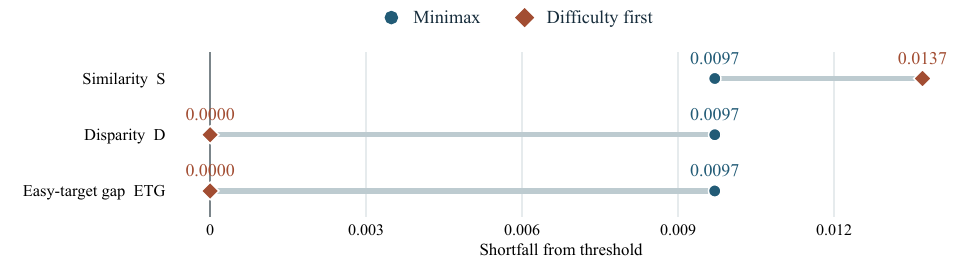}
\caption{Geometric trade-offs in four-way ORHA. Each row connects two designs on one metric. The horizontal axis measures shortfall relative to the better reference, with zero indicating attainment. Minimizing the largest shortfall leaves all three near 0.0097. Prioritizing the two difficulty bounds meets both but increases the similarity shortfall to 0.0137.}
\label{fig:tradeoff}
\end{figure}

Could a larger support close the ORHA similarity gap? Each fold contains only $\binom{16}{4}=1820$ four-image sets, so we can enumerate them all. With within-gallery balance, uniform marginal target frequencies, and full hard-negative coverage, the minimum worst shortfall averaged across four folds is $0.00970519$. Even the full support cannot meet all three geometric thresholds simultaneously (Figure~\ref{fig:tradeoff}).

Under the rounded difficulty bounds $D\le0.47492997$ and $E\le0.26780462$, the dual upper bound on $S$ is $0.73260118$ and the attained value is $0.73260098$. This bound applies to the current pool, three visual spaces, and specified thresholds. It constrains geometry. BEE also depends on query scores.

\paragraph{Verifying the certificate.}
We minimize negative similarity subject to the two difficulty bounds. To compute the dual objective, we multiply the dual marginals for equalities, inequality bounds, and variable upper bounds by their respective right-hand sides and sum the products. The dual objective differs from the primal by at most $2\times10^{-7}$. Negating it gives the similarity upper bound $0.7326011796$. Appendix~\ref{app:design} details the linearization. We retain the inputs needed to recompute the floating-point certificate and restrict subsequent exposure smoothing to the finite support.

\subsection{RQ5. Does gallery design transfer to new image pools and query modalities?}
\label{sec:rq-transfer}
We first retain EEG queries and frozen decoders but replace the official images with 480 held-out photographs to examine coverage and error. We then switch to text and speech to test for changes in protocol order and model rankings and compare designs on 1,000-image pools.

\subsubsection{Symmetric protocols on held-out pools of 480 images}
\label{sec:heldout-gallery}
Both Symmetric-Hard and \cm\ eliminate the gallery-only Bayes advantage. At matched similarity, can an exposure floor for each hard pair reduce differences in target difficulty? Ten THINGS-EEG2 participants share a 480-image pool, and the 10 Alljoined-1.6M participants each have a separate 480-image pool. Held-out images are disjoint from each model's fitting and validation sets. Both experiments reuse the original participants. The pools overlap by 55 images, and some images appeared in earlier diagnostics. After freezing gallery weights, both protocols reuse the same single-trial EEG and two-seed NEAR + DreamSim scores.

A direct comparison also changes average similarity. We mix the design with higher aggregate similarity with analytic uniform $N$-way until $S$ agrees. This matches the minimum of the space-specific mean similarities.

For the 480-image pools we search a finite support. If the initial solution puts nearly all weight on the uniform component, we expand the support using image features. Each expanded eight-way linear solve has a 30-second limit in both cohorts. On timeout we retain the feasible solution from the base support.

\begin{table}[H]\centering
\caption{Symmetric-Hard $\to$ \cm\ on held-out pools of 480 images. Native designs use their own galleries. Matched designs have equal aggregate similarity $S$. Both have zero leakage and marginal frequency bias within $10^{-7}$. BEE (pp) uses equal query budgets.}
\label{tab:heldout-gallery}
\adjustbox{max width=\linewidth}{\begin{tabular}{llcccccc}\toprule
Setting & Dataset & $K$ & $S\uparrow$ & Coverage (\%)$\uparrow$ & $D\downarrow$ & ETG$\downarrow$ & BEE$\downarrow$\\\midrule
Native & THINGS-EEG2 & 4 & $.9057\to.8824$ & $74.24\to100$ & $.7849\to.4141$ & $.3719\to.1825$ & $7.445\to5.602$\\
Native & Alljoined-1.6M & 4 & $.9057\to.8453$ & $73.74\to100$ & $.8615\to.6108$ & $.3815\to.2098$ & $6.189\to5.119$\\
Native & THINGS-EEG2 & 8 & $.7661\to.5000$ & $55.77\to100$ & $.7988\to.7177$ & $.3592\to.3215$ & $6.080\to5.991$\\
Native & Alljoined-1.6M & 8 & $.7770\to.6534$ & $57.21\to100$ & $.8880\to.7076$ & $.3699\to.2957$ & $4.278\to4.374$\\
\midrule
Matched & THINGS-EEG2 & 4 & $.8824\to.8824$ & $74.24\to100$ & $.7727\to.4141$ & $.3594\to.1825$ & $7.160\to5.602$\\
Matched & Alljoined-1.6M & 4 & $.8453\to.8453$ & $76.25\to100$ & $.8381\to.6108$ & $.3625\to.2098$ & $6.118\to5.119$\\
Matched & THINGS-EEG2 & 8 & $.5000\to.5000$ & $100\to100$ & $.7177\to.7177$ & $.3215\to.3215$ & $5.991\to5.991$\\
Matched & Alljoined-1.6M & 8 & $.6401\to.6401$ & $78.59\to100$ & $.8163\to.7059$ & $.3455\to.2961$ & $4.503\to4.335$\\
\bottomrule\end{tabular}}
\end{table}

Even with matched $S$, four-way protocols assign different distractors to individual targets. \cm\ covers 100\% of designated hard negatives in both cohorts while reducing difficulty disparity and ETG (Table~\ref{tab:heldout-gallery}).

With equal EEG query counts, NEAR's BEE also falls at the cost of evaluating more explicit galleries per query. Mean counts rise from 1.85 to 15.69 on THINGS-EEG2 and from 1.79 to 13.84 on Alljoined. The same frozen model scores $2.43$ pp higher under \cm\ on THINGS-EEG2 (paired 95\% interval $[1.96,2.87]$). The Alljoined difference is $+0.31$ pp with an interval of $[-0.011,0.690]$ spanning zero. With a fixed model, the gaps reflect the retrieval difficulty of the two gallery designs.

Computation limits the eight-way comparison. After exhausting the 30-second expansion budget, the shared THINGS-EEG2 pool and five individual Alljoined pools use the analytic uniform distribution. The two matched THINGS-EEG2 designs therefore coincide. Matched similarity in the remaining five Alljoined pools ranges from 0.7729 to 0.7850. All five show higher coverage and lower disparity and ETG. The table includes all ten Alljoined pools.

\subsubsection{Protocol order reversals in text and speech retrieval}
\label{sec:crossmodal}
If cues arise from how images are grouped, the same audit applies to text and speech. We hold galleries fixed and track which protocol favors each model and which model performs better within each protocol.
\paragraph{Data and scoring.}
COCO 2017 validation contains 5,000 images with 25,014 captions. The Flickr30k Karpathy test split contains 1,000 images with 5,000 captions \citep{lin2014coco,young2014flickr,karpathy2015alignments}. We divide COCO into five disjoint 1,000-image pools. The original Flickr8k Audio test split contains 1,000 images with 5,000 official recordings \citep{hodosh2013flickr,harwath2015speech}. The two Flickr test sets share 30 images. We average queries within image before aggregating Top-1 under each protocol.

Text retrieval uses frozen CLIP ViT-B/32, CLIP ViT-B/16, SigLIP Base/16, and MobileCLIP2-S0 \citep{radford2021clip,zhai2023siglip,faghri2025mobileclip}, loading the last through OpenCLIP \citep{ilharco2021openclip}. For speech, we either transcribe with Whisper tiny.en and apply the text models, or map waveforms directly to the CLIP image space with Wav2CLIP \citep{radford2023whisper,wu2022wav2clip}.

\paragraph{Fixed galleries and matched target frequencies.}
All models share galleries built from CLIP ViT-B/32 cosine similarity. Random draws eight random galleries per target. Target-Hard selects the anchor's nearest neighbors. Balanced-Hard rotates targets at fixed candidates and weights. We again standardize query scores and mean centrality within each gallery and add them with equal weights.

We build separate matched galleries to give every image total target probability $1/N$ in both protocols. Each image anchors one gallery. For each distractor column we solve a linear assignment maximizing total similarity, excluding each anchor and its previously selected images. Each column permutes the image IDs, so every image appears exactly $K$ times. Both protocols share these galleries and weights. We use 2,000 paired, exponentially weighted resamples of target images within pools, holding galleries fixed and sharing resampling weights across models and rules.

\begin{figure}[!htbp]
\centering
\includegraphics[width=\linewidth]{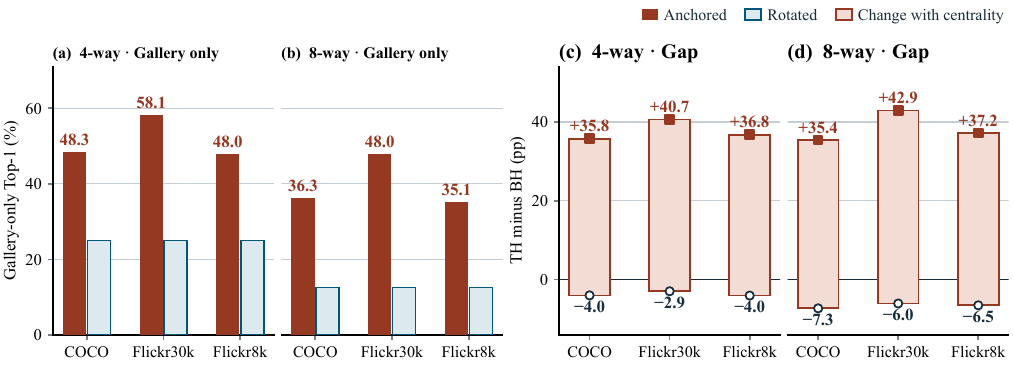}
\caption{Cross-modal gallery leakage and protocol order reversals. (a)--(b) Gallery-only centrality Top-1 on the original galleries. (c)--(d) Matched galleries with fixed candidates, weights, and marginal target frequencies. Open circles and filled squares show model-average protocol gaps (Target-Hard minus Balanced-Hard) before and after adding centrality. Table~\ref{tab:crossmodal-gallery} gives paired intervals for the change.}
\label{fig:crossmodal-reversal}
\end{figure}

\paragraph{Leakage and frequency matching.}
In the original eight-way galleries, centrality achieves $36.28\%$, $48.00\%$, and $35.10\%$ on COCO, Flickr30k, and Flickr8k Audio, respectively. Balancing returns all three to $12.50\%$ (Figure~\ref{fig:crossmodal-reversal}, Table~\ref{tab:crossmodal-gallery}). Matched galleries retain higher similarity than Random. Even with gallery distributions and target frequencies matched, adding centrality switches the mean protocol gap (Target-Hard minus Balanced-Hard) from negative to positive in all six settings. Every 95\% interval for the change lies above zero. The original and matched supports contain different candidate sets, so frequency alone cannot account for the difference between their effects.

\paragraph{Protocol order and model ranking.}
All 26 model--setting combinations across the original four- and eight-way galleries exhibit protocol order reversals. Every model scores higher on Balanced-Hard before adding centrality and higher on Target-Hard afterward (Table~\ref{tab:crossmodal-models}). Eight-way COCO illustrates how this happens. Mean Top-1 falls under both protocols, from 69.84\% to 65.85\% on Target-Hard and from 74.20\% to 44.50\% on Balanced-Hard. The larger decline on Balanced-Hard reverses the ordering.

Model rankings remain stable. Kendall $\tau$ between protocols equals $1.000$ on both original and matched galleries, with and without centrality. Direct waveform retrieval with Wav2CLIP performs near chance. Models using Whisper transcriptions account for most of the above-chance speech retrieval performance.

\begingroup
\setlength{\intextsep}{6pt}
\begin{table}[!tp]
\centering\footnotesize
\renewcommand{\arraystretch}{0.96}
\caption{Text and speech audits. (a) Gallery-only prediction using centrality. (b) Change in the protocol gap after adding centrality to galleries rebuilt to match gallery and target distributions. TH and BH denote Target-Hard and Balanced-Hard.}
\label{tab:crossmodal-gallery}
\setlength{\tabcolsep}{4pt}
\begin{tabular*}{\linewidth}{@{\extracolsep{\fill}}lrrrrrr@{}}
\toprule
\multicolumn{7}{@{}l}{\textbf{(a) Gallery-only centrality Top-1 (\%)}} \\
Dataset & $K$ & Random & TH & BH & Matched TH & Matched BH \\ \midrule
COCO 2017 val & 4 & 25.14 & 48.34 & 25.00 & 73.22 & 25.00 \\
COCO 2017 val & 8 & 12.38 & 36.28 & 12.50 & 62.14 & 12.50 \\
Flickr30k & 4 & 24.50 & 58.10 & 25.00 & 80.70 & 25.00 \\
Flickr30k & 8 & 12.47 & 48.00 & 12.50 & 76.00 & 12.50 \\
Flickr8k Audio & 4 & 24.69 & 48.00 & 25.00 & 77.70 & 25.00 \\
Flickr8k Audio & 8 & 12.75 & 35.10 & 12.50 & 70.20 & 12.50 \\
\bottomrule\end{tabular*}
\par\medskip
\begin{tabular*}{\linewidth}{@{\extracolsep{\fill}}lrrrrr@{}}
\toprule
\multicolumn{6}{@{}l}{\textbf{(b) Matched marginal target frequencies}} \\
Dataset & $K$ & Target TV & Similarity & TH$-$BH (pp) & Gap change [95\% CI] (pp) \\ \midrule
COCO 2017 val & 4 & $0.2771\to0.0000$ & 0.4676 / 0.7089 & $-3.99\to+35.75$ & +39.74 [+39.03, +40.43] \\
COCO 2017 val & 8 & $0.2759\to0.0000$ & 0.4677 / 0.6746 & $-7.28\to+35.45$ & +42.72 [+42.06, +43.39] \\
Flickr30k & 4 & $0.2800\to0.0000$ & 0.4857 / 0.6826 & $-2.94\to+40.65$ & +43.60 [+42.16, +45.00] \\
Flickr30k & 8 & $0.3008\to0.0000$ & 0.4867 / 0.6469 & $-6.04\to+42.87$ & +48.92 [+47.52, +50.28] \\
Flickr8k Audio & 4 & $0.2838\to0.0000$ & 0.5165 / 0.7274 & $-4.03\to+36.77$ & +40.81 [+39.52, +42.05] \\
Flickr8k Audio & 8 & $0.3014\to0.0000$ & 0.5172 / 0.6950 & $-6.51\to+37.23$ & +43.74 [+42.52, +44.91] \\
\bottomrule\end{tabular*}
\par\smallskip
\parbox{\linewidth}{\footnotesize TV is the total variation distance between marginal target distributions (original $\to$ matched). Similarity is mean within-gallery cosine similarity for Random / matched galleries. The protocol gap is TH minus BH (raw $\to$ with centrality). Gap change is the effect of adding centrality on that gap.}

\par\medskip
\nextfloat\caption{Protocol order and model rankings on the original galleries. (a) Model-average Top-1 and protocol gaps before and after adding centrality. (b) Raw Top-1 by frozen model and rank agreement across protocols. TH and BH denote Target-Hard and Balanced-Hard.}
\label{tab:crossmodal-models}
\setlength{\tabcolsep}{4pt}
\begin{tabular*}{\linewidth}{@{\extracolsep{\fill}}lrrrr@{}}
\toprule
\multicolumn{5}{@{}l}{\textbf{(a) Model-average Top-1 (\%)}} \\
Dataset & $K$ & TH & BH & TH$-$BH (pp) \\ \midrule
COCO 2017 val & 4 & $76.95\to66.00$ & $79.69\to49.69$ & $-2.74\to+16.31$ \\
COCO 2017 val & 8 & $69.84\to65.85$ & $74.20\to44.50$ & $-4.35\to+21.35$ \\
Flickr30k & 4 & $86.83\to77.94$ & $89.46\to54.12$ & $-2.62\to+23.82$ \\
Flickr30k & 8 & $81.45\to81.35$ & $86.56\to51.81$ & $-5.11\to+29.54$ \\
Flickr8k Audio & 4 & $69.37\to62.91$ & $71.42\to46.55$ & $-2.05\to+16.36$ \\
Flickr8k Audio & 8 & $61.74\to60.18$ & $65.64\to41.50$ & $-3.89\to+18.68$ \\
\bottomrule\end{tabular*}
\par\medskip
\adjustbox{max width=\linewidth}{\begin{tabular}{@{}lrrrrrrr@{}}
\toprule
\multicolumn{8}{@{}l}{\textbf{(b) Raw Top-1 of frozen models (\%, TH / BH)}} \\
Dataset & $K$ & CLIP B/32 & CLIP B/16 & SigLIP & MobileCLIP2 & Wav2CLIP & Kendall $\tau$ \\ \midrule
COCO 2017 val & 4 & 71.41 / 75.36 & 74.05 / 76.69 & 82.33 / 84.03 & 80.03 / 82.68 & -- & 1.000 \\
COCO 2017 val & 8 & 63.15 / 68.96 & 66.08 / 70.54 & 76.51 / 79.53 & 73.64 / 77.76 & -- & 1.000 \\
Flickr30k & 4 & 83.48 / 86.53 & 85.44 / 88.00 & 90.14 / 92.25 & 88.28 / 91.05 & -- & 1.000 \\
Flickr30k & 8 & 76.64 / 82.74 & 79.72 / 84.85 & 86.42 / 90.29 & 83.04 / 88.38 & -- & 1.000 \\
Flickr8k Audio & 4 & 75.92 / 79.12 & 78.68 / 80.66 & 86.34 / 87.96 & 81.98 / 84.75 & 23.92 / 24.61 & 1.000 \\
Flickr8k Audio & 8 & 68.18 / 74.02 & 71.68 / 75.95 & 81.72 / 84.78 & 75.74 / 80.70 & 11.40 / 12.72 & 1.000 \\
\bottomrule\end{tabular}}
\par\smallskip
\parbox{\linewidth}{\footnotesize (a) We weight models equally within each protocol. Arrows run from raw to centrality-augmented scores. The gap is TH minus BH. (b) A dash indicates a model unused for text. Kendall $\tau$ compares raw model rankings between protocols within a setting.}

\end{table}
\endgroup

\subsubsection{Cross-modal transfer of \cm}
\label{sec:coverage-transfer}

\paragraph{Construction and controls.}
On 1,000-image pools, minimizing the largest geometric shortfall can leave the easiest tenth of targets far below the mean difficulty. Across the seven pools in Section~\ref{sec:crossmodal}, we prioritize minimizing ETG while keeping $S$ at least as high and $D$ at most as high as in the original configuration. We retain within-gallery balance, uniform marginal target frequencies, and the neighbor exposure floor.

We compute similarity percentiles in CLIP ViT-B/32, SigLIP Base/16, and MobileCLIP2-S0, expand the support with hard sets for easier targets, and allow mixtures with frequency-balanced gallery distributions. Selection uses only image geometry. Genuine queries and existing model scores enter after freezing.

Original Symmetric-Hard maximizes CLIP ViT-B/32 similarity. The multi-space variant directly maximizes $S$. Both independently select gallery weights under conditional balance and uniform marginal frequencies. In each pool we mix the higher-$S$ design with analytic uniform $N$-way until $S$ agrees. Individual space means can still differ by up to $0.0242$.

To separate objective and support effects, we also recompute both controls on the expanded support. Ablations vary the thresholds and ETG weight (1, 2, 5, 10), maximize the mean difficulty of the easiest tenth, and compare unconstrained exposure smoothing with smoothing that limits the ETG increase to $10^{-5}$. We probe feasibility by varying $S,D$ thresholds and solving gallery-level problems. Certificates apply to the enumerated galleries or groups and the analytic uniform component.

\paragraph{Equal-budget comparisons.}
We sample 32 distinct images per model and one genuine query per image. The five COCO pools receive quotas of 7, 7, 6, 6, and 6, with aggregation by pool size. For each model we use finite-population variance to compute root mean squared error relative to full-protocol Top-1, then average models equally.

We report two budgets. Exact integration evaluates all explicit galleries plus the analytic uniform component at fixed query count. Equal-score evaluation also fixes 16 galleries per query, giving 2,048 and 4,096 candidate scores per model in four- and eight-way retrieval, respectively. Total variance includes both query and gallery sampling. A separate single-thread CPU experiment compares a 60-second construction limit with full search.

\paragraph{Results at matched similarity.}
At matched $S$, the ETG-first configuration of \cm\ narrows the gap between the easiest tenth and the mean for all three datasets at both candidate counts. Relative to multi-space Symmetric-Hard, ETG falls by $0.0049$--$0.0375$. Both $D$ and exact-integration BEE fall relative to each control in all six settings. Hard-negative coverage reaches 100\%, with zero Bayes advantage, marginal frequency bias, and exact-integration gallery sampling error (Table~\ref{tab:coverage-transfer-metrics}).

These gains depend on the objective. Minimizing the largest threshold shortfall originally gave higher ETG than similarity-matched Symmetric-Hard in all six settings. Matching $S$ between the two \cm\ configurations, directly optimizing ETG reduces it by $0.0827$--$0.1185$.

Recomputing controls on the same expanded support preserves the aggregate ETG advantage in all six settings. At pool level, ETG is slightly higher than the controls in the second COCO pool for both candidate counts, and $D$ is slightly higher for four-way Flickr30k. Before matching, prioritizing ETG narrows the similarity gap in all six settings, but original Symmetric-Hard retains a $0.0024$--$0.0774$ advantage in $S$.

\begin{table}[H]
\centering\small
\caption{Geometry and budget performance of ETG-first \cm\ on seven 1,000-image pools. Comparisons with original and multi-space Symmetric-Hard match aggregate similarity $S$ separately. Unmatched comparisons retain each design's native galleries.}
\label{tab:coverage-transfer-metrics}
\setlength{\tabcolsep}{2.5pt}
\adjustbox{max width=\linewidth}{\begin{tabular}{@{}lrrrrrrrrr@{}}
\toprule
\multicolumn{10}{@{}l}{\textbf{(a) Original control at matched similarity}} \\
Dataset & $K$ & $L\downarrow$ & Matched $S$ & $D\downarrow$ & Bias$\downarrow$ & Gallery error$\downarrow$ & BEE$\downarrow$ & Coverage$\uparrow$ & ETG$\downarrow$ \\ \midrule
COCO 2017 val & 4 & 0 & 0.9447 & $0.7101\to0.5991$ & 0 & 0 & $6.201\to5.295$ & $53.24\to100.00$ & $0.1885\to0.0932$ \\
COCO 2017 val & 8 & 0 & 0.8561 & $0.8110\to0.7055$ & 0 & 0 & $5.564\to4.678$ & $76.94\to100.00$ & $0.2414\to0.1628$ \\
Flickr30k & 4 & 0 & 0.9337 & $0.6996\to0.5926$ & 0 & 0 & $4.751\to3.917$ & $48.83\to100.00$ & $0.2055\to0.0943$ \\
Flickr30k & 8 & 0 & 0.8059 & $0.7852\to0.7286$ & 0 & 0 & $3.993\to3.202$ & $69.51\to100.00$ & $0.2505\to0.1766$ \\
Flickr8k Audio & 4 & 0 & 0.8978 & $0.6649\to0.5481$ & 0 & 0 & $5.737\to4.597$ & $47.53\to100.00$ & $0.2510\to0.1767$ \\
Flickr8k Audio & 8 & 0 & 0.7863 & $0.7648\to0.6503$ & 0 & 0 & $4.567\to3.888$ & $69.19\to100.00$ & $0.2900\to0.2326$ \\
\bottomrule\end{tabular}}
\par\medskip
\adjustbox{max width=\linewidth}{\begin{tabular}{@{}lrrrrrrr@{}}
\toprule
\multicolumn{8}{@{}l}{\textbf{(b) Native galleries of the original control and a comparison with the earlier design}} \\
Dataset & $K$ & $S\uparrow$ & $D\downarrow$ & BEE$\downarrow$ & Coverage$\uparrow$ & ETG$\downarrow$ & ETG, prior vs. new \\ \midrule
COCO 2017 val & 4 & $0.9497\to0.9452$ & $0.7108\to0.5993$ & $6.270\to5.300$ & $53.24\to100.00$ & $0.1889\to0.0932$ & $0.2163\to0.1070$ \\
COCO 2017 val & 8 & $0.9090\to0.8561$ & $0.8271\to0.7055$ & $6.320\to4.678$ & $76.94\to100.00$ & $0.2506\to0.1628$ & $0.2676\to0.1682$ \\
Flickr30k & 4 & $0.9361\to0.9337$ & $0.7000\to0.5926$ & $4.776\to3.917$ & $48.83\to100.00$ & $0.2058\to0.0943$ & $0.2263\to0.1078$ \\
Flickr30k & 8 & $0.8820\to0.8059$ & $0.7997\to0.7286$ & $4.830\to3.202$ & $69.51\to100.00$ & $0.2652\to0.1766$ & $0.2984\to0.1806$ \\
Flickr8k Audio & 4 & $0.9163\to0.8978$ & $0.6727\to0.5481$ & $5.967\to4.597$ & $47.53\to100.00$ & $0.2543\to0.1767$ & $0.2905\to0.1926$ \\
Flickr8k Audio & 8 & $0.8638\to0.7863$ & $0.7878\to0.6503$ & $5.459\to3.888$ & $69.19\to100.00$ & $0.3043\to0.2326$ & $0.3254\to0.2427$ \\
\bottomrule\end{tabular}}
\par\medskip
\adjustbox{max width=\linewidth}{\begin{tabular}{@{}lrrrrrrrr@{}}
\toprule
\multicolumn{9}{@{}l}{\textbf{(c) Multi-space control at matched similarity}} \\
Dataset & $K$ & Matched $S$ & $D\downarrow$ & BEE$\downarrow$ & Equal-score BEE$\downarrow$ & Coverage$\uparrow$ & ETG$\downarrow$ & Same-support ETG \\ \midrule
COCO 2017 val & 4 & 0.9452 & $0.6160\to0.5993$ & $5.757\to5.300$ & $5.821\to5.390$ & $54.65\to100.00$ & $0.0981\to0.0932$ & $0.0950\to0.0932$ \\
COCO 2017 val & 8 & 0.8561 & $0.7464\to0.7055$ & $5.122\to4.678$ & $5.256\to4.828$ & $80.25\to100.00$ & $0.1796\to0.1628$ & $0.1672\to0.1628$ \\
Flickr30k & 4 & 0.9337 & $0.6875\to0.5926$ & $4.490\to3.917$ & $4.545\to4.003$ & $50.37\to100.00$ & $0.1043\to0.0943$ & $0.0985\to0.0943$ \\
Flickr30k & 8 & 0.8059 & $0.7879\to0.7286$ & $3.694\to3.202$ & $3.816\to3.340$ & $72.91\to100.00$ & $0.1989\to0.1766$ & $0.1860\to0.1766$ \\
Flickr8k Audio & 4 & 0.8978 & $0.6000\to0.5481$ & $5.315\to4.597$ & $5.392\to4.720$ & $49.67\to100.00$ & $0.1878\to0.1767$ & $0.1840\to0.1767$ \\
Flickr8k Audio & 8 & 0.7863 & $0.7646\to0.6503$ & $4.330\to3.888$ & $4.470\to4.035$ & $71.14\to100.00$ & $0.2701\to0.2326$ & $0.2575\to0.2326$ \\
\bottomrule\end{tabular}}
\par\smallskip
\parbox{\linewidth}{\footnotesize Arrows point to ETG-first \cm. Panels (a) and (b) use archived original Symmetric-Hard, and (c) uses its multi-space variant. The last column in (b) matches $S$ with the earlier \cm\ design. In (c) it reoptimizes the control on the same expanded support and rematches $S$. Leakage, gallery error, and BEE are in pp. Bias and coverage are percentages. A single zero applies to both designs. Leakage, bias, and exact gallery error are also zero in (b) and (c). Equal-score BEE uses 16 galleries per query.}

\end{table}

\begin{figure}[!htbp]
\centering
\includegraphics[width=\linewidth]{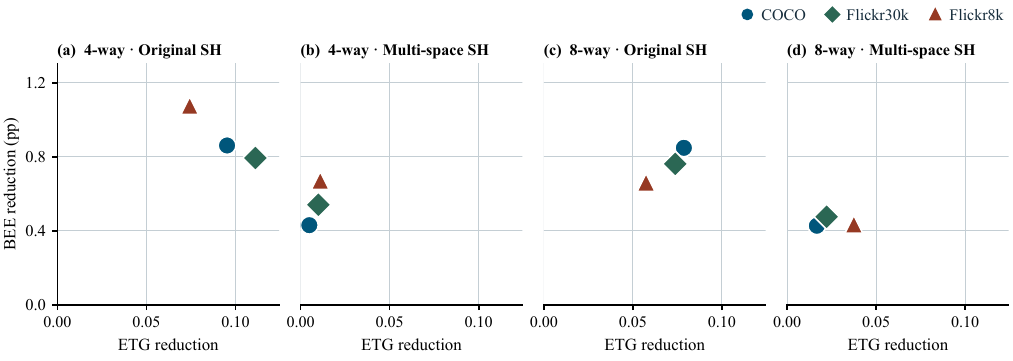}
\caption{ETG and BEE reductions under cross-modal \cm. After matching similarity separately to original and multi-space Symmetric-Hard (SH), both axes show the control value minus the \cm\ value. Larger reductions lie farther right or higher. BEE uses 32 queries per model and 16 galleries per query.}
\label{fig:coverage-transfer-gains}
\end{figure}

\paragraph{The cost of lower estimation error.}
With equal numbers of queries and candidate scores, prioritizing ETG reduces total BEE by $0.662$--$1.077$ pp relative to original Symmetric-Hard and by $0.428$--$0.672$ pp relative to the multi-space version (Figure~\ref{fig:coverage-transfer-gains}). The two error components often move in opposite directions. Relative to the original control, gallery sampling error increases in five of six settings, yet total error falls after accounting for query sampling (Table~\ref{tab:coverage-transfer-budget}).

Equal score counts can entail different runtimes. In four-way COCO, replaying 2,048 candidate scores takes 2.37 ms for original Symmetric-Hard and 6.40 ms for \cm, excluding image and query encoding.

We test both candidate counts in each of seven pools. With a 60-second construction limit, ETG falls below both archived control values in 13 of 14 combinations. The longest runtime including final verification is $60.79$ seconds. With the full search, ETG falls below both controls in all 14 combinations.

In the seven paired geometric solves, expanding the support and extending solver time both lower ETG. Lower-tail optimization on the original support converges in eight combinations. The expanded lower-tail solves and all 28 gallery-level solves exhaust their budgets. Exposure smoothing with a cap on the ETG increase reduces exposure error in all 14 combinations.

\begin{table}[H]
\centering\small
\caption{Budget and cost at matched similarity. (a) Arrows run from original Symmetric-Hard to \cm\ at equal query and candidate score counts. Gallery error includes only gallery sampling. Total BEE also includes query sampling. (b) Construction times per image pool.}
\label{tab:coverage-transfer-budget}
\setlength{\tabcolsep}{4pt}
\begin{tabular*}{\linewidth}{@{\extracolsep{\fill}}lrrrrr@{}}
\toprule
\multicolumn{6}{@{}l}{\textbf{(a) Matched $S$ and candidate score counts per model}} \\
Dataset & $K$ & Scores & Gallery error (pp) & Total BEE (pp) & Scoring (ms) \\ \midrule
COCO 2017 val & 4 & 2,048 & $0.755\to0.983$ & $6.247\to5.385$ & $2.37\to6.40$ \\
COCO 2017 val & 8 & 4,096 & $1.128\to1.196$ & $5.677\to4.828$ & $3.65\to8.23$ \\
Flickr30k & 4 & 2,048 & $0.662\to0.826$ & $4.797\to4.003$ & $1.89\to8.59$ \\
Flickr30k & 8 & 4,096 & $0.938\to0.947$ & $4.102\to3.340$ & $3.12\to7.21$ \\
Flickr8k Audio & 4 & 2,048 & $0.832\to1.072$ & $5.797\to4.720$ & $2.05\to5.39$ \\
Flickr8k Audio & 8 & 4,096 & $1.094\to1.077$ & $4.697\to4.035$ & $3.28\to6.62$ \\
\bottomrule\end{tabular*}
\par\medskip
\begin{tabular*}{\linewidth}{@{\extracolsep{\fill}}lrrrrrr@{}}
\toprule
\multicolumn{7}{@{}l}{\textbf{(b) Construction and search time per pool}} \\
Dataset & $K$ & Base support (s) & Original SH (s) & Prior design (s) & Time-limited (s) & Total search (s) \\ \midrule
COCO 2017 val & 4 & 3.33 & 0.29 & 5.21 & 13.63 & 313.23 \\
COCO 2017 val & 8 & 3.02 & 0.88 & 4.26 & 48.32 & 555.67 \\
Flickr30k & 4 & 3.44 & 0.33 & 4.85 & 16.35 & 862.00 \\
Flickr30k & 8 & 3.01 & 1.10 & 3.57 & 39.74 & 505.55 \\
Flickr8k Audio & 4 & 3.59 & 0.38 & 4.60 & 15.10 & 319.42 \\
Flickr8k Audio & 8 & 3.19 & 1.15 & 4.04 & 60.73 & 426.37 \\
\bottomrule\end{tabular*}
\par\smallskip
\parbox{\linewidth}{\footnotesize (a) Timings cover one replay of frozen scores at equal candidate scoring budgets, excluding encoding. (b) Prior runtime comes from the archive. The time-limited run includes local support preparation. Total search sums measured optimization times. Same-support control solves and smoothing diagnostics are recorded separately.}

\end{table}

\subsection{RQ6. How much improvement depends on the correct query?}
\label{sec:decoder-application}
Calibration can improve a model's accuracy by distinguishing images that match the query or by favoring candidates that more frequently serve as targets. A balanced protocol provides a testable reference. If we draw a query independently from the same participant and pair it at random with a target and gallery, any scoring rule has chance accuracy in expectation.

To assess how much of the calibration gain depends on correct pairing, we estimate a fixed correction for each candidate image from reference EEG collected during the fitting phase. We select calibration strength on validation images, separately within each ORHA fold. The checkpoint, galleries, and gallery weights remain fixed throughout the comparison. Appendix~\ref{app:model} gives the calibration formula and describes the training data.

\paragraph{Query-dependent gain.}
Write $A_{\rm real}(f)$ for Top-1 under scoring rule $f$ with genuine pairs. Let $A_{\rm ind}(f)$ denote Top-1 when the query is independent of the gallery and target conditional on participant and test fold. To compute this empirical expectation, we fix the galleries, correct positions, and weights and enumerate all observed queries from that participant and fold. Independent draws allow a correct pairing by chance. Ties receive equal shares of the credit.

We subtract any calibration benefit that remains without correct pairing from the gain with genuine queries. For rules $f_0,f_1$ before and after calibration, define
\begin{equation}
\label{eq:qdg}
 \begin{aligned}
 \Delta_{\rm real}&=A_{\rm real}(f_1)-A_{\rm real}(f_0),\\
 \Delta_{\rm ind}&=A_{\rm ind}(f_1)-A_{\rm ind}(f_0),\\
 \mathrm{QDG}&=\Delta_{\rm real}-\Delta_{\rm ind}.
 \end{aligned}
\end{equation}
Query-dependent gain (QDG) compares the effects of the same calibration on genuine and independent queries. If conditional target probabilities are uniform given all visible information, participant, and fold, and the query is independent of the target and gallery, the predicted position is independent of the correct position. Every rule has expected accuracy $1/K$, so $\Delta_{\rm ind}=0$ and QDG equals the gain on genuine queries. Under anchoring, $\Delta_{\rm ind}$ can be nonzero.

\paragraph{Calibration gains at a fixed checkpoint.}

Consider four-way THINGS-EEG2. On Target-Hard, 0.82 pp of the 1.81 pp calibration gain persists with independent queries, leaving a QDG of 0.99 pp. On Balanced-Hard, independent-query accuracy is 25\% before and after calibration. The entire 0.88 pp gain with genuine pairs contributes to QDG. Subtracting the independent-query gain substantially narrows the difference between protocols.

In four-way Target-Hard, fold-specific selection yields a QDG of 0.07 pp for ORHA. The Alljoined and ORHA intervals both span zero (Figure~\ref{fig:decoder-query-attribution}, Table~\ref{tab:decoder-qdg}).
Varying training data, personal adaptation, and validation selection also changes the model. In Appendix~\ref{app:model}, we compare these configurations with our baselines and the same shared parent model. We also report ablations in which gallery-conditioned training yields small or negative gains.

\begingroup
\setlength{\intextsep}{4pt}
\begin{figure}[!htbp]
\centering
\includegraphics[width=\linewidth]{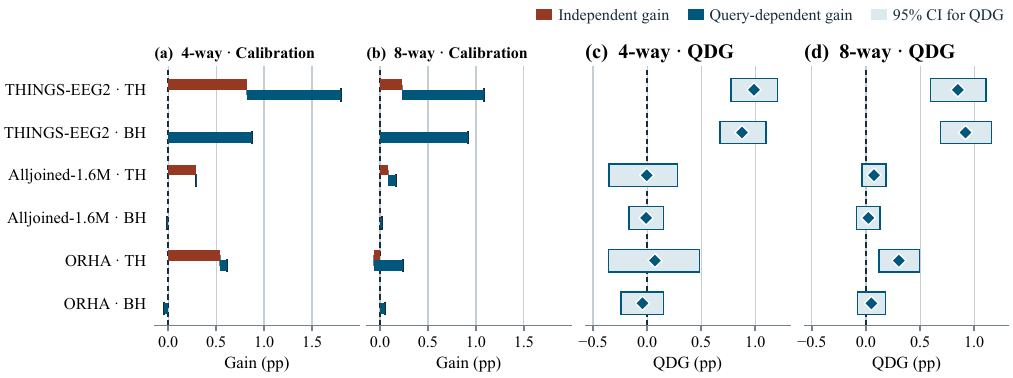}
\caption{Calibration at a frozen checkpoint. (a)--(b) Brown bars show independent-query gains. Blue bars extend from those values to the black ticks marking gains with genuine queries. (c)--(d) Diamonds show the difference (QDG) and bands show paired participant-level 95\% intervals. TH and BH denote Target-Hard and Balanced-Hard. Cohort sizes are 10, 10, and 41.}
\label{fig:decoder-query-attribution}
\end{figure}
\endgroup

\begin{table}[H]
\centering\small
\caption{Four-way reference calibration at fixed checkpoints and galleries. Independent-query Top-1 is in percent and all differences are in pp. Intervals are paired participant-level 95\% intervals.}
\label{tab:decoder-qdg}
\setlength{\tabcolsep}{6pt}
\adjustbox{max width=\linewidth}{\begin{tabular}{@{}lrrrrr@{}}
\toprule
Dataset & Protocol & Indep. Top-1 (\%) & $\Delta_{\rm real}$ & $\Delta_{\rm ind}$ & QDG [95\% CI] \\ \midrule
THINGS-EEG2 & Balanced-Hard & $25.00\to 25.00$ & $+0.88$ & $0.00$ & $+0.88$ $[0.67, 1.10]$ \\
THINGS-EEG2 & Target-Hard & $22.09\to 22.91$ & $+1.81$ & $+0.82$ & $+0.99$ $[0.78, 1.20]$ \\
Alljoined-1.6M & Balanced-Hard & $25.00\to 25.00$ & $-0.01$ & $0.00$ & $-0.01$ $[-0.17, 0.15]$ \\
Alljoined-1.6M & Target-Hard & $22.11\to 22.40$ & $+0.29$ & $+0.29$ & $0.00$ $[-0.35, 0.28]$ \\
ORHA & Balanced-Hard & $25.00\to 25.00$ & $-0.04$ & $0.00$ & $-0.04$ $[-0.24, 0.15]$ \\
ORHA & Target-Hard & $22.21\to 22.75$ & $+0.61$ & $+0.54$ & $+0.07$ $[-0.36, 0.48]$ \\
\bottomrule
\end{tabular}}

\end{table}

\section{Discussion and conclusion}
\paragraph{Interpreting high accuracy in hard retrieval.}
In a target-anchored gallery, the correct image often matches the query and resembles several distractors. When these relations coincide frequently, a score can reflect both query evidence and the construction rule. A direct diagnostic is to remove the query and measure gallery-only accuracy. If each candidate has a valid query, retaining the images and their order while rotating the targets uniformly tests how much of the original advantage survives.

\paragraph{What a benchmark should release.}
Candidate IDs, visible order, gallery probabilities, and conditional target probabilities allow others to merge repeated galleries and recompute the Bayes advantage. If generation probabilities are unknown, benchmark reports can provide gallery-only prediction accuracy with intervals. Interpreting model rankings also requires checking whether rotation changes each image's share of the test distribution.

Two protocols with equal candidate similarity can concentrate hard negatives on different targets. Reporting coverage and disparity alongside similarity exposes this difference. In four-way ORHA a similarity gap remains even after exhaustive enumeration. In eight-way retrieval on some 480-image pools the solver falls back to uniform sampling after a timeout. The first case requires changing the constraints or pool. The second warrants testing a larger computational budget. The 1,000-image experiments also show that better estimation precision can require longer scoring times. Query counts, candidate score counts, and measured runtime capture different costs.

\paragraph{Scope of the evidence.}
THINGS-EEG2 and Alljoined provide independent EEG cohorts but share the 200 official test images also used for the EVD-Bench reconstruction. Several speech pipelines share a Whisper transcriber, and the Flickr test sets overlap. Some fixed pools supported multiple development iterations. Paired intervals describe differences for the stimuli and cohorts studied. QDG is conditional on the chosen protocol and empirical query distribution.

\paragraph{Conclusion.}
Choosing the most similar distractors can make the target easier to guess. Uniformly rotating genuine queries on a fixed gallery measures how much of a scoring advantage survives removal of that cue. \cm\ adds uniform marginal target frequencies and neighbor exposure constraints so that every image faces hard comparisons. An interpretable retrieval score should convey how difficult the task is, how often the candidates alone reveal the answer, and how much correctly paired queries add.

\section*{Reproducibility}
We document the galleries, frozen scores, validation choices, and scripts used to generate the tables in our project archive. Appendix~\ref{app:model} specifies training, calibration, and ablations.

\section*{Impact statement}
Gallery audits help benchmark users assess how strongly retrieval scores depend on queries and reduce the risk of mistaking candidate cues for EEG decoding ability. We use existing EEG recordings, images, captions, and recorded speech. Redistribution is subject to the terms of the respective sources.

\begingroup\small\setlength{\bibsep}{1.65pt plus 0.15pt}\bibliography{references}
\bibliographystyle{plainnat}\endgroup

\clearpage
\appendix
\section{Geometric optimization and budget estimation}\label{app:design}

\subsection{Linearizing the lower-tail mean}
The linear program jointly controls mean similarity, the range of target difficulty, and the easy-target gap. Introduce variables $S_f,D_f,E_f$ per fold $f$. In every visual space $s$, impose $S_f\le\bar h^s$. Let $a_s,b_s$ bound all $h_i^s$ from above and below, respectively, and require $D_f\ge a_s-b_s$. For the easiest tenth, the following threshold representation uses $\alpha=0.1$.
\[
 T_\alpha(h)=\max_t\left[t-\frac1{\alpha N}\sum_i(t-h_i)_+\right].
\]
As $t$ increases, more targets fall below it and the slope of the piecewise linear objective changes from positive to negative. The $\lceil\alpha N\rceil$-th smallest $h_i$ is an optimal threshold. Expanding the positive parts includes the smallest $\lfloor\alpha N\rfloor$ values fully and only the fraction of the boundary value needed to reach $\alpha N$. Use a separate threshold in each space, introduce $z_i\ge0$, $z_i\ge t-h_i$, and impose $E_f\ge\bar h^s-t+(\alpha N)^{-1}\sum_i z_i$. Constraining threshold shortfalls via the across-fold means of $S_f,D_f,E_f$ gives the joint linear program.

\subsection{Finite-population query error}

Even after exact integration over galleries, the sampled participants, images, and trials vary. For a fixed model, let $V_{ufit}$ be the gallery-weighted hit rate for participant $u$, fold $f$, target $i$, and trial $t$. Average equally over folds, images, and trials within participant to obtain $m_u$. We sample $b=4$ of $U$ participants and $n=8/F$ of $N_f$ images in each of $F$ folds. Let $S_m^2$ be the finite-population sample variance of $m_u$, $S_{uf}^2$ the within-fold sample variance of image-level trial means, and $\sigma_{ufi}^2$ the population variance of single-trial hit rates for one image. The ordinary sampling estimator is unbiased. The law of total variance yields
\[
\begin{aligned}
\mathrm{MSE}={}&(1-b/U)S_m^2/b\\
 &+\frac{1}{bF^2 n}\sum_f
 \left[(1-n/N_f)\mathbb E_u S_{uf}^2+
              \mathbb E_{u,i}\sigma_{ufi}^2\right].
\end{aligned}
\]
The first term reflects participant sampling. Conditional on the participant, sampling images without replacement introduces the finite-population correction. Sampling one trial per selected image contributes the final variance term. To compute BEE, we take the square root of each model's mean squared error and then average equally across models. We retain 368 sets of frozen scores for these experiments.

\section{EEG recordings and protocol-specific results}\label{app:eeg}
\subsection{Stimulus-locked scalp potentials}

\begin{figure}[H]
\centering
\includegraphics[width=\linewidth]{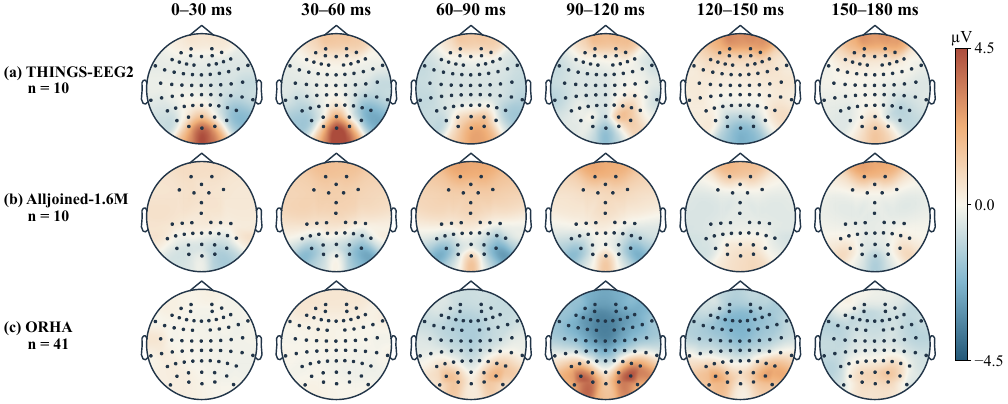}
\caption{Stimulus-locked EEG topographies in six consecutive 30 ms windows. (a) THINGS-EEG2, session 1 test recording, 63 electrodes. (b) Alljoined-1.6M, first four test recordings in session 1, 32 electrodes. (c) ORHA, runs 7--8, 64 electrodes. Dots mark electrode positions on a standard 10--5 head model. All 18 panels share a zero-centered potential scale ($\mu\mathrm V$).}
\label{fig:scalp-erp}
\end{figure}

Figure~\ref{fig:scalp-erp} compares mean scalp potentials 0--180 ms after photograph onset across cohorts. For visualization we retain all EEG electrodes, reference them to the instantaneous mean of the 30 electrodes common to all cohorts, and subtract each trial's 100 ms prestimulus baseline. We exclude trials if another event occurs within 180 ms of onset or if any channel exceeds $150\,\mu\mathrm{V}$ peak to peak over the baseline and plotting window. We average accepted trials within participant, then weight participants equally. Retrieval models use only 17 posterior channels.

\subsection{Frozen models and visual representations}

We adapt eight baselines to the same retrieval task. For AlignVis, we interpolate the 100 Hz inputs to the length required by the original NICE encoder and use DreamSim features \citep{rajabi2025,song2024,fu2023dreamsim}. For ViEEG, we retain the original EEG encoder and three visual branches \citep{liu2026vieeg}, using CLIP RN50 and foreground masks from torchvision's LR-ASPP \citep{he2016resnet,radford2021clip,howard2019lraspp}. Our UBP implementation retains the original projection layers, visual blur, and moving average of matching scores. We use blur levels of 45, 51, and 57 during training and the middle level at test time \citep{wu2025ubp}.

For AVDE, we implement the LaBraM retrieval branch, fine-tuning the last two layers, readout, and retrieval head \citep{dai2026avde,jiang2024labram}. For NeuroBridge, we use four visual views with their corresponding smoothing masks during training \citep{neurobridge2026}. We replace the classification heads of EEGNet, ShallowConvNet, and DeepConvNet with retrieval projections and adapt their temporal convolutions to 100 Hz \citep{lawhern2018eegnet,schirrmeister2017}.

For THINGS-EEG2 and Alljoined, we use the CLIP ViT-H/14 features released with ATM \citep{li2024atm,cherti2023scaling,dosovitskiy2021vit}. For ORHA, we use CLIP RN50 \citep{radford2021clip}. We construct the main EEG galleries using DreamSim, original DINO ViT-B/16 (DINO-base), and CLIP features \citep{fu2023dreamsim,caron2021dino,radford2021clip}. For the public benchmark audits, we also use DINOv2 ViT-B/14 \citep{oquab2024dinov2}.

\subsection{Single trials and trial averaging}

Table~\ref{tab:model-panel} gives single-trial Top-1 for eight frozen models under four protocols. For Random on THINGS-EEG2, we reuse the frozen NEAR galleries, with 16 sets per target. Using the same scores for 10 participants and two seeds, we recompute Target-Hard accuracy to check that the score matrices align with the galleries.

{\small
\setlength{\tabcolsep}{4pt}
\begin{longtable}{llrrrrrrrr}
\caption{Single-trial Top-1 (\%) for eight frozen models. R, TH, BH, and SH denote Random, Target-Hard, Balanced-Hard, and Symmetric-Hard.}\label{tab:model-panel}\\
\toprule
Dataset & Model & \multicolumn{4}{c}{Four-way} & \multicolumn{4}{c}{Eight-way}\\
\cmidrule(lr){3-6}\cmidrule(lr){7-10}
& & R & TH & BH & SH & R & TH & BH & SH\\
\midrule
\endfirsthead
\multicolumn{10}{l}{\tablename~\thetable\ (continued)}\\
\toprule
Dataset & Model & \multicolumn{4}{c}{Four-way} & \multicolumn{4}{c}{Eight-way}\\
\cmidrule(lr){3-6}\cmidrule(lr){7-10}
& & R & TH & BH & SH & R & TH & BH & SH\\
\midrule
\endhead
\midrule
\endfoot
\endlastfoot
THINGS-EEG2 & NeuroBridge & 61.90 & 46.99 & 51.94 & 50.40 & 44.94 & 28.89 & 37.04 & 36.82 \\
THINGS-EEG2 & AlignVis & 60.26 & 43.97 & 50.43 & 49.51 & 43.79 & 26.55 & 35.97 & 35.94 \\
THINGS-EEG2 & ViEEG + RN50 & 55.64 & 40.24 & 44.69 & 43.92 & 38.82 & 23.83 & 30.81 & 30.86 \\
THINGS-EEG2 & UBP & 49.95 & 35.57 & 40.71 & 39.63 & 32.69 & 17.93 & 26.11 & 26.34 \\
THINGS-EEG2 & DeepConvNet & 40.47 & 31.22 & 33.97 & 32.88 & 24.18 & 16.44 & 20.06 & 20.13 \\
THINGS-EEG2 & AVDE retrieval & 38.17 & 30.16 & 32.83 & 31.86 & 22.57 & 15.10 & 19.14 & 19.08 \\
THINGS-EEG2 & EEGNet & 31.82 & 27.78 & 29.26 & 28.43 & 17.38 & 15.29 & 15.80 & 15.64 \\
THINGS-EEG2 & ShallowConvNet & 26.04 & 25.76 & 25.47 & 25.38 & 13.03 & 12.42 & 12.84 & 12.85 \\
Alljoined-1.6M & NeuroBridge & 32.63 & 26.34 & 29.79 & 29.93 & 17.83 & 11.77 & 16.22 & 16.47 \\
Alljoined-1.6M & AlignVis & 33.81 & 27.33 & 31.04 & 30.85 & 19.05 & 12.47 & 16.95 & 17.11 \\
Alljoined-1.6M & ViEEG + RN50 & 34.23 & 27.97 & 30.17 & 30.32 & 19.41 & 13.37 & 16.93 & 17.14 \\
Alljoined-1.6M & UBP & 28.13 & 23.99 & 26.66 & 26.65 & 14.65 & 10.80 & 14.03 & 14.18 \\
Alljoined-1.6M & DeepConvNet & 25.38 & 23.98 & 25.10 & 25.03 & 12.68 & 11.94 & 12.60 & 12.59 \\
Alljoined-1.6M & AVDE retrieval & 25.73 & 24.07 & 25.00 & 25.44 & 12.97 & 11.36 & 12.65 & 12.96 \\
Alljoined-1.6M & EEGNet & 25.05 & 23.11 & 25.19 & 25.21 & 12.39 & 10.71 & 12.49 & 12.37 \\
Alljoined-1.6M & ShallowConvNet & 25.10 & 24.63 & 25.31 & 25.19 & 12.42 & 12.04 & 12.65 & 12.65 \\
ORHA & NeuroBridge & 29.42 & 24.14 & 26.70 & 26.15 & 16.04 & 11.83 & 15.71 & 14.82 \\
ORHA & AlignVis & 29.06 & 23.41 & 26.88 & 25.97 & 15.62 & 11.38 & 15.25 & 14.77 \\
ORHA & ViEEG + RN50 & 30.29 & 24.58 & 27.07 & 25.90 & 16.50 & 12.69 & 16.39 & 15.62 \\
ORHA & UBP & 28.11 & 23.98 & 26.10 & 26.10 & 15.01 & 11.68 & 14.62 & 13.84 \\
ORHA & DeepConvNet & 26.05 & 22.84 & 25.09 & 24.92 & 13.18 & 11.51 & 13.31 & 13.08 \\
ORHA & AVDE retrieval & 25.51 & 22.60 & 25.42 & 25.10 & 13.40 & 10.62 & 13.27 & 12.86 \\
ORHA & EEGNet & 26.01 & 22.22 & 25.13 & 25.32 & 13.04 & 10.58 & 12.92 & 12.64 \\
ORHA & ShallowConvNet & 25.37 & 24.03 & 25.31 & 25.20 & 12.75 & 11.72 & 12.67 & 12.67 \\
\bottomrule

\end{longtable}
}

{\small
\setlength{\tabcolsep}{4pt}
\begin{longtable}{llrrrrr}
\caption{Eight-way Top-1 (\%) with four-trial means and full-gallery accuracy. TH, BH, and SH denote the three hard eight-way protocols. Full galleries contain 200 shared images or 16 images per ORHA fold.}\label{tab:multishot}\\
\toprule
Dataset & Model & TH & BH & SH & Full (1 trial) & Full (4 trials)\\
\midrule
\endfirsthead
\multicolumn{7}{l}{\tablename~\thetable\ (continued)}\\
\toprule
Dataset & Model & TH & BH & SH & Full (1 trial) & Full (4 trials)\\
\midrule
\endhead
\midrule
\endfoot
\endlastfoot
THINGS-EEG2 & NeuroBridge & 41.64 & 50.41 & 50.18 & 6.00 & 13.28 \\
THINGS-EEG2 & AlignVis & 40.29 & 52.24 & 52.37 & 6.02 & 14.86 \\
THINGS-EEG2 & ViEEG + RN50 & 33.45 & 43.00 & 42.78 & 4.33 & 9.40 \\
THINGS-EEG2 & UBP & 23.64 & 33.84 & 34.36 & 3.04 & 5.68 \\
THINGS-EEG2 & DeepConvNet & 19.28 & 24.03 & 24.38 & 1.62 & 2.36 \\
THINGS-EEG2 & AVDE retrieval & 19.46 & 24.74 & 24.58 & 1.45 & 2.63 \\
THINGS-EEG2 & EEGNet & 16.81 & 17.81 & 17.63 & 0.79 & 0.95 \\
THINGS-EEG2 & ShallowConvNet & 12.37 & 12.76 & 12.80 & 0.51 & 0.52 \\
Alljoined-1.6M & NeuroBridge & 12.97 & 18.52 & 18.87 & 0.87 & 1.18 \\
Alljoined-1.6M & AlignVis & 14.55 & 21.28 & 20.57 & 1.04 & 1.73 \\
Alljoined-1.6M & ViEEG + RN50 & 15.07 & 20.09 & 20.25 & 1.16 & 1.60 \\
Alljoined-1.6M & UBP & 11.53 & 15.41 & 15.76 & 0.64 & 1.03 \\
Alljoined-1.6M & DeepConvNet & 12.43 & 12.93 & 12.94 & 0.65 & 0.62 \\
Alljoined-1.6M & AVDE retrieval & 11.55 & 12.64 & 12.84 & 0.56 & 0.45 \\
Alljoined-1.6M & EEGNet & 10.78 & 12.10 & 12.07 & 0.50 & 0.43 \\
Alljoined-1.6M & ShallowConvNet & 12.32 & 12.72 & 12.80 & 0.47 & 0.57 \\
ORHA & NeuroBridge & 12.94 & 17.42 & 16.02 & 8.05 & 9.38 \\
ORHA & AlignVis & 12.44 & 16.67 & 15.60 & 7.95 & 8.99 \\
ORHA & ViEEG + RN50 & 13.91 & 18.50 & 17.20 & 8.51 & 9.53 \\
ORHA & UBP & 12.54 & 16.37 & 15.24 & 7.59 & 8.35 \\
ORHA & DeepConvNet & 11.03 & 13.35 & 12.97 & 6.63 & 6.54 \\
ORHA & AVDE retrieval & 10.71 & 13.87 & 13.15 & 6.55 & 6.80 \\
ORHA & EEGNet & 10.71 & 12.99 & 12.86 & 6.58 & 6.40 \\
ORHA & ShallowConvNet & 12.54 & 12.91 & 12.67 & 6.35 & 6.57 \\
\bottomrule

\end{longtable}
}

\subsection{Increasing the number of trials per photograph}
To vary query quality, we average four EEG trials per image. Table~\ref{tab:near-averaged} reports raw NEAR + DreamSim accuracy. Table~\ref{tab:multishot} gives eight-way and full-gallery results for the eight frozen models. Both comparisons use participants as the statistical units.
\begin{table}[H]\centering
\caption{Raw NEAR + DreamSim Top-1 (\%) after averaging four EEG trials.}\label{tab:near-averaged}
\adjustbox{max width=\linewidth}{\begin{tabular}{lccccc}\toprule
Dataset & $K$ & Random & Target-Hard & Balanced-Hard & Symmetric-Hard\\\midrule
THINGS-EEG2 & 4 & 75.21 & 58.90 & 63.59 & 61.76 \\
THINGS-EEG2 & 8 & 60.59 & 42.00 & 50.17 & 50.01 \\
Alljoined-1.6M & 4 & 38.03 & 29.28 & 34.44 & 33.47 \\
Alljoined-1.6M & 8 & 22.22 & 14.83 & 19.99 & 20.13 \\
ORHA & 4 & 29.37 & 22.26 & 26.14 & 24.89 \\
ORHA & 8 & 15.86 & 11.91 & 15.50 & 14.28 \\
\bottomrule

\end{tabular}}
\end{table}

\section{Training, calibration, and ablations for the EEG application}\label{app:model}
\subsection{Reference calibration and model comparisons}

\paragraph{Independent candidate scoring and reference calibration.}
The model scores each EEG--image pair independently as $s(q,i)$. For individual training, we use only the participant's own training EEG. For shared training, we pool training EEG across known participants in the cohort, fit a parent model, and adapt it to each individual. We use one checkpoint per seed in each setting and aggregate results after scoring.
Some images score highly for many queries. To estimate this tendency, we compute an image-specific correction using a common bank of reference queries. Log-moment calibration takes the form
\begin{equation}
\label{eq:decoder-calibration}
 s'(q,i)=s(q,i)-\frac{\alpha}{\beta}\log\!\left[\frac{1}{M}\sum_{m=1}^{M}\exp\{\beta s(q_m^{\rm fit},i)\}\right].
\end{equation}
Here $s(q,i)$ is the frozen score for query $q$ and image $i$, $M$ is the reference count, $\beta$ sets the scale of the exponential moment, and $\alpha$ controls calibration strength. Equation~\eqref{eq:decoder-calibration} draws on the fact that the likelihood ratio $p(q\mid i)/p(q)$ has mean one under the marginal query distribution. Adding a query-specific constant to every score preserves within-gallery ranks but changes exponential moments across queries. A likelihood-ratio interpretation therefore requires assumptions about the score scale and reference distribution (Section~\ref{sec:decoder-ablation}).

We sample up to 1,024 fitting images per participant without replacement and use their repeated fitting trials as reference queries. We select temperature, calibration strength, and training configuration for each protocol on validation data, separately within each ORHA fold. Raw and calibrated scores share a frozen checkpoint. Section~\ref{sec:decoder-recipes} details training and selection.

\begin{figure}[!htbp]
\centering
\includegraphics[width=\linewidth]{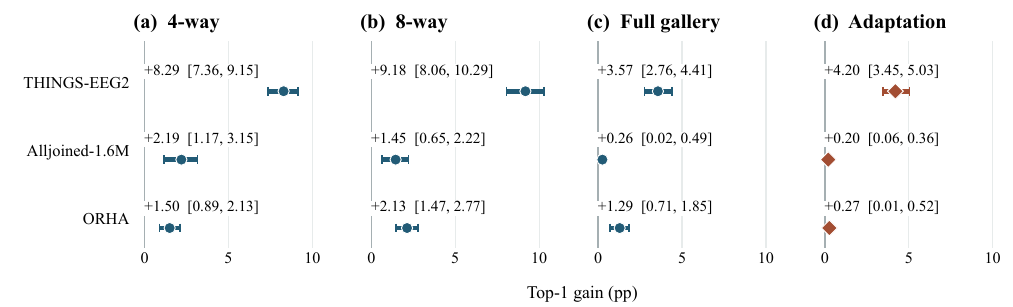}
\caption{Single-model Top-1 gains (pp). (a)--(c) Circles show gains over our strongest single-model baseline, using \cm\ for four- and eight-way retrieval. (d) Diamonds show full-gallery gains of personal adaptation over the same shared parent. Panels share a horizontal scale. Lines are paired participant-level 95\% intervals. Labels give estimates and intervals. Cohort sizes are 10, 10, and 41.}
\label{fig:decoder-protocol-gains}
\end{figure}

\paragraph{Retrieval under leakage-free protocols.}
Figure~\ref{fig:decoder-protocol-gains} and Table~\ref{tab:decoder-core} compare four- and eight-way \cm\ and full-gallery retrieval. The gaps relative to our single-model baselines reflect the combined effects of shared training, personal adaptation, validation selection, and reference calibration. In the full comparison, four-way ORHA Target-Hard reaches 24.52\% versus 24.58\% for the baseline, with a difference interval of $[-0.79,0.69]$ pp. Section~\ref{sec:decoder-tables} specifies training access and comparators by protocol.

\begin{table}[!htbp]
\centering\small
\caption{Model application under the evaluation framework. Arrows run from the highest Top-1 (\%) among our eight single-model baselines to one model initialized across known participants and adapted to each individual.}
\label{tab:decoder-core}
\setlength{\tabcolsep}{11pt}
\adjustbox{max width=\linewidth}{\begin{tabular}{@{}lrrr@{}}
\toprule
Dataset & \cm\ 4-way & \cm\ 8-way & Full gallery \\ \midrule
THINGS-EEG2 & $53.96\to 62.24$ & $38.89\to 48.07$ & $6.02\to 9.58$ \\
Alljoined-1.6M & $31.50\to 33.70$ & $17.93\to 19.38$ & $1.16\to 1.41$ \\
ORHA & $27.51\to 29.01$ & $16.06\to 18.19$ & $8.51\to 9.79$ \\
\bottomrule
\end{tabular}}

\end{table}

\paragraph{Personal adaptation.}
Relative to direct inference from the same parent checkpoint, adaptation raises full-gallery Top-1 by 4.20, 0.20, and 0.27 pp on THINGS-EEG2, Alljoined, and ORHA. Paired intervals are $[3.45,5.03]$, $[0.06,0.36]$, and $[0.01,0.52]$.

The effect of target rotation during training varies by cohort. Relative to uniform contrastive learning, rotating genuine targets changes mean Top-1 across the 11 primary settings by approximately $+0.05$, $-0.24$, and $-0.07$ pp for THINGS-EEG2, Alljoined, and ORHA. Nine Alljoined settings have paired intervals entirely below zero. Exact prior correction, weighting by prior strength, and candidate-specific scaling also yield no consistent gain. Section~\ref{sec:decoder-ablation} reports training controls and runtimes.

\subsection{Training, selection, and calibration settings}
\label{sec:decoder-recipes}

\paragraph{Models and training access.}
We use the NeuroBridge EEG encoder and projection for THINGS-EEG2, AlignVis for the shared Alljoined and ORHA models, and ViEEG for the individual Alljoined model \citep{neurobridge2026,rajabi2025,liu2026vieeg}. We optimize with AdamW \citep{loshchilov2019adamw}. We train and predict separately for each seed, selecting configurations and checkpoints on validation data for each setting. We hold the checkpoint fixed when evaluating reference calibration. In the eight-baseline audit, each model retains the same scoring rule across protocols. We record model labels, parent weights, and calibration candidates in the frozen manifest.

The shared THINGS-EEG2 model trains on fitting images outside the official test pool. All ten participants share the fitting images, and we sample available EEG by image. The shared Alljoined training pool contains 11,574 distinct photographs, with multiple records per photograph available for sampling. Training and validation concepts are disjoint. We train ORHA separately for each of four image splits, using only known participants' fitting-image trials in that fold. Individual adaptation uses only the corresponding participant's fitting records.

In the same cohort order, the main shared models train for 84, 24, and 260 epochs with batch sizes 256, 256, and 16. Individual adaptation runs for up to 18 epochs on THINGS-EEG2, 15 for gallery-conditioned Alljoined, and 8 for ORHA and the matched interventions. Validation includes the unmodified parent as epoch zero and compares parents and adaptations under uniform batch contrastive and gallery-conditioned losses. The control disabling trial averaging retains the same fitting photographs, primary trials, and random streams.

\paragraph{Reference samples, selection, and scoring cost.}
For each participant and fold, we sample up to 1,024 fitting images without replacement and include all available fitting trials for those images. The reference sampling seeds are 20261127 in our archived code and 20000027 in the separate experiment. The reference query count $M$ is 4,096, 2,048, and 128 per fold for THINGS-EEG2, Alljoined, and ORHA, respectively. We pair each image separately with the reference EEG to obtain a fixed correction for that image.

Log-moment calibration uses inverse temperatures $\beta\in\{6,14,30\}$ and coefficients $\alpha\in\{0.25,0.5,1\}$, retaining $\alpha=0$ for raw scores. Location--scale calibration replaces the log moment with the reference mean, floors the image-specific reference standard deviation at 0.025, and scales by that deviation raised to $0.5$ or $1$. We also consider scale-only variants.

We select checkpoints using validation photographs unseen during training. To choose the calibration method and training configuration, we fix up to 128 validation images and their genuine queries. Our selection criterion is validation $A_{\rm real}-A_{\rm ind}$ for Target-Hard and validation Top-1 for the other protocols. For \cm, we use a validation proxy that mixes 70\% Symmetric-Hard with 30\% analytic uniform galleries. At test time, we use the frozen \cm\ galleries. On ORHA, we select configurations independently in each fold, keeping fitting, validation, and test images disjoint. To evaluate calibration, we weight the frozen test pair scores using the explicit gallery weights and the analytic uniform component.

Per participant and seed, 24 single-trial draws on THINGS-EEG2 yield 4,800 score rows with trial reuse across draws. Alljoined has 800 single trials and ORHA has 64 per fold. With pools of 200, 200, and 16 images, the respective test matrices contain 960,000, 160,000, and 1,024 scores. The reference matrix adds $MN$ scores, where $N$ is the pool size. The independent-query audit enumerates the gallery--query product distribution from these matrices without re-encoding EEG.

Each matched intervention trains for eight epochs. Per seed there are 152 updates on THINGS-EEG2, 56--96 on Alljoined, and 16 per ORHA fold. Each epoch encodes one input per training image, potentially averaging two genuine trials. With batch size $B$ and training gallery size $K$, all arms share a $B\times B$ score matrix. We compute role losses in parallel over $K^2$ score positions per gallery and aggregate according to the estimator. Anchor risk uses one role. Gallery losses increase computation even at equal step counts (Table~\ref{tab:decoder-cost}).

\subsection{Results across all protocols}
\label{sec:decoder-tables}
We evaluate 11 primary settings per cohort, comprising five protocols at each of two candidate counts and one full-gallery evaluation. We report analytic uniform $N$-way separately. TH, BH, SH, and CM denote Target-Hard, Balanced-Hard, Symmetric-Hard, and \cm. In Tables~\ref{tab:decoder-full-things}, \ref{tab:decoder-full-alljoined}, and~\ref{tab:decoder-full-orha}, we use the highest test point estimate among eight participant-specific single models as the baseline for each setting. Paired intervals against this baseline are descriptive and unadjusted for multiplicity. The ensemble column reports the best archived ensemble point estimate. For ENIGMA, we adapt the image branch, retain the original EEG layers and image training terms, and use 17-channel inputs for 36 training epochs per participant \citep{kneeland2026enigma}.

With shared training across known participants, personal adaptation, and protocol-specific validation selection, our single model exceeds the baseline Top-1 point estimate in 32 of 33 primary settings. Paired participant-level 95\% intervals have positive lower bounds in 31. Participant-specific training exceeds the same baseline in 11/11, 9/11, and 9/11 settings across the three cohorts. The shared model scores higher than our adaptation of the ENIGMA image branch in 33/33 settings and higher than the archived ensembles in 26/33. Table~\ref{tab:decoder-qdg-eight} isolates reference calibration at the same checkpoint.

\begin{table}[H]
\centering\small
\caption{Single-trial THINGS-EEG2 results. Accuracy columns report Top-1 (\%) and differences are in pp.}
\label{tab:decoder-full-things}
\setlength{\tabcolsep}{4pt}
\adjustbox{max width=\linewidth}{\begin{tabular}{@{}lrrrrrrr@{}}
\toprule
Setting & Best single & Baseline & Individual & Adapted & Adapted $-$ Baseline (pp) & ENIGMA & Ensemble \\ \midrule
4/Random & NeuroBridge & 61.90 & 66.42 & 69.79 & $+7.89$ $[7.13, 8.67]$ & 49.69 & 66.51 \\
4/TH & NeuroBridge & 46.99 & 52.43 & 56.18 & $+9.19$ $[8.05, 10.36]$ & 38.06 & 50.30 \\
4/BH & NeuroBridge & 51.94 & 56.35 & 59.88 & $+7.94$ $[6.94, 8.92]$ & 40.42 & 56.21 \\
4/SH & NeuroBridge & 50.40 & 55.35 & 58.73 & $+8.34$ $[7.45, 9.27]$ & 38.72 & 55.32 \\
4/CM & NeuroBridge & 53.96 & 58.99 & 62.24 & $+8.29$ $[7.36, 9.15]$ & 42.21 & 58.68 \\
4/Uniform & NeuroBridge & 61.75 & 66.44 & 69.88 & $+8.14$ $[7.46, 8.84]$ & 49.74 & 66.49 \\
8/Random & NeuroBridge & 44.94 & 50.47 & 54.36 & $+9.41$ $[8.44, 10.39]$ & 32.65 & 50.41 \\
8/TH & NeuroBridge & 28.89 & 35.43 & 38.44 & $+9.55$ $[8.41, 10.71]$ & 21.89 & 32.10 \\
8/BH & NeuroBridge & 37.04 & 42.10 & 45.70 & $+8.66$ $[7.50, 9.81]$ & 26.14 & 41.85 \\
8/SH & NeuroBridge & 36.82 & 42.12 & 45.68 & $+8.87$ $[7.80, 10.00]$ & 25.96 & 42.00 \\
8/CM & NeuroBridge & 38.89 & 44.41 & 48.07 & $+9.18$ $[8.06, 10.29]$ & 27.60 & 44.18 \\
8/Uniform & NeuroBridge & 44.85 & 50.43 & 54.22 & $+9.37$ $[8.38, 10.39]$ & 32.53 & 50.33 \\
Full & AlignVis (NICE + DreamSim) & 6.02 & 8.51 & 9.58 & $+3.57$ $[2.76, 4.41]$ & 3.11 & 8.19 \\
\bottomrule
\end{tabular}}

\end{table}

\begin{table}[H]
\centering\small
\caption{Single-trial Alljoined-1.6M results. Columns follow the preceding table.}
\label{tab:decoder-full-alljoined}
\setlength{\tabcolsep}{4pt}
\adjustbox{max width=\linewidth}{\begin{tabular}{@{}lrrrrrrr@{}}
\toprule
Setting & Best single & Baseline & Individual & Adapted & Adapted $-$ Baseline (pp) & ENIGMA & Ensemble \\ \midrule
4/Random & ViEEG + RN50 & 34.23 & 35.04 & 36.30 & $+2.07$ $[0.69, 3.33]$ & 25.65 & 36.51 \\
4/TH & ViEEG + RN50 & 27.97 & 28.12 & 29.09 & $+1.11$ $[0.04, 2.11]$ & 25.77 & 28.95 \\
4/BH & AlignVis (NICE + DreamSim) & 31.04 & 30.45 & 32.08 & $+1.04$ $[0.07, 2.32]$ & 25.25 & 32.42 \\
4/SH & AlignVis (NICE + DreamSim) & 30.85 & 30.35 & 32.51 & $+1.66$ $[0.92, 2.38]$ & 25.48 & 32.12 \\
4/CM & ViEEG + RN50 & 31.50 & 31.97 & 33.70 & $+2.19$ $[1.17, 3.15]$ & 25.28 & 33.30 \\
4/Uniform & ViEEG + RN50 & 34.22 & 35.12 & 36.28 & $+2.06$ $[0.73, 3.36]$ & 25.52 & 36.58 \\
8/Random & ViEEG + RN50 & 19.41 & 19.93 & 20.96 & $+1.55$ $[0.54, 2.48]$ & 12.85 & 21.21 \\
8/TH & ViEEG + RN50 & 13.37 & 14.07 & 14.53 & $+1.16$ $[0.46, 1.86]$ & 12.19 & 13.53 \\
8/BH & AlignVis (NICE + DreamSim) & 16.95 & 17.21 & 18.58 & $+1.63$ $[0.85, 2.44]$ & 12.75 & 18.19 \\
8/SH & ViEEG + RN50 & 17.14 & 17.25 & 18.90 & $+1.76$ $[0.85, 2.63]$ & 12.98 & 18.64 \\
8/CM & ViEEG + RN50 & 17.93 & 18.46 & 19.38 & $+1.45$ $[0.65, 2.22]$ & 12.89 & 19.48 \\
8/Uniform & ViEEG + RN50 & 19.48 & 20.06 & 20.97 & $+1.49$ $[0.46, 2.44]$ & 12.89 & 21.25 \\
Full & ViEEG + RN50 & 1.16 & 1.26 & 1.41 & $+0.26$ $[0.02, 0.49]$ & 0.52 & 1.47 \\
\bottomrule
\end{tabular}}

\end{table}

\begin{table}[H]
\centering\small
\caption{Single-trial ORHA results. Individual and shared configurations use fold-specific validation images. We average seeds and folds within participant.}
\label{tab:decoder-full-orha}
\setlength{\tabcolsep}{4pt}
\adjustbox{max width=\linewidth}{\begin{tabular}{@{}lrrrrrrr@{}}
\toprule
Setting & Best single & Baseline & Individual & Adapted & Adapted $-$ Baseline (pp) & ENIGMA & Ensemble \\ \midrule
4/Random & ViEEG + RN50 & 30.29 & 31.65 & 34.59 & $+4.29$ $[3.53, 5.06]$ & 26.51 & 30.92 \\
4/TH & ViEEG + RN50 & 24.58 & 23.77 & 24.52 & $-0.06$ $[-0.79, 0.69]$ & 24.50 & 24.74 \\
4/BH & ViEEG + RN50 & 27.07 & 27.77 & 28.47 & $+1.40$ $[0.67, 2.12]$ & 25.76 & 28.15 \\
4/SH & NeuroBridge & 26.15 & 26.31 & 26.23 & $+0.08$ $[-0.78, 0.98]$ & 25.30 & 26.80 \\
4/CM & ViEEG + RN50 & 27.51 & 28.21 & 29.01 & $+1.50$ $[0.89, 2.13]$ & 25.46 & 28.14 \\
4/Uniform & ViEEG + RN50 & 30.48 & 32.04 & 35.06 & $+4.58$ $[3.77, 5.39]$ & 26.55 & 31.29 \\
8/Random & ViEEG + RN50 & 16.50 & 17.75 & 19.40 & $+2.91$ $[2.25, 3.56]$ & 13.64 & 17.26 \\
8/TH & ViEEG + RN50 & 12.69 & 12.68 & 13.50 & $+0.81$ $[0.12, 1.48]$ & 12.23 & 12.95 \\
8/BH & ViEEG + RN50 & 16.39 & 17.17 & 18.74 & $+2.36$ $[1.67, 3.04]$ & 13.45 & 16.89 \\
8/SH & ViEEG + RN50 & 15.62 & 15.76 & 16.65 & $+1.04$ $[0.39, 1.69]$ & 12.99 & 15.76 \\
8/CM & ViEEG + RN50 & 16.06 & 16.89 & 18.19 & $+2.13$ $[1.47, 2.77]$ & 13.33 & 16.45 \\
8/Uniform & ViEEG + RN50 & 16.35 & 17.39 & 18.77 & $+2.42$ $[1.78, 3.04]$ & 13.42 & 17.05 \\
Full & ViEEG + RN50 & 8.51 & 9.08 & 9.79 & $+1.29$ $[0.71, 1.85]$ & 6.72 & 8.91 \\
\bottomrule
\end{tabular}}

\end{table}

\begin{table}[H]
\centering\small
\caption{Eight-way attribution of reference calibration. Independent-query Top-1 is in percent and all differences are in pp. Intervals are paired participant-level 95\% intervals.}
\label{tab:decoder-qdg-eight}
\setlength{\tabcolsep}{6pt}
\adjustbox{max width=\linewidth}{\begin{tabular}{@{}lrrrrr@{}}
\toprule
Dataset & Protocol & Indep. Top-1 (\%) & $\Delta_{\rm real}$ & $\Delta_{\rm ind}$ & QDG [95\% CI] \\ \midrule
THINGS-EEG2 & Balanced-Hard & $12.50\to 12.50$ & $+0.92$ & $0.00$ & $+0.92$ $[0.69, 1.16]$ \\
THINGS-EEG2 & Target-Hard & $9.35\to 9.58$ & $+1.08$ & $+0.23$ & $+0.85$ $[0.60, 1.11]$ \\
Alljoined-1.6M & Balanced-Hard & $12.50\to 12.50$ & $+0.02$ & $0.00$ & $+0.02$ $[-0.09, 0.13]$ \\
Alljoined-1.6M & Target-Hard & $9.49\to 9.58$ & $+0.16$ & $+0.09$ & $+0.07$ $[-0.04, 0.19]$ \\
ORHA & Balanced-Hard & $12.50\to 12.50$ & $+0.05$ & $0.00$ & $+0.05$ $[-0.08, 0.18]$ \\
ORHA & Target-Hard & $9.38\to 9.32$ & $+0.24$ & $-0.07$ & $+0.30$ $[0.12, 0.49]$ \\
\bottomrule
\end{tabular}}

\end{table}

\subsection{Mechanisms and ablations of gallery-conditioned training}
\label{sec:decoder-ablation}

\paragraph{Log-prior offset.}
With a known training gallery sampler, the log probability of generating the gallery from each target can enter the logits as an offset, related to logit adjustment for class imbalance \citep{menon2021logit}. Given a batch $B$ of distinct images, draw an anchor $i$ uniformly, select $m$ hard partners, and fill the remaining places uniformly without replacement to reach $K$ images. For $j\ne i$, the partner score $r_i(j)>0$ mixes a softmax over visual cosine similarities with the uniform distribution. With two partners, the unordered pair has weight $r_i(j)r_i(k)$. Let $e_m$ be the elementary symmetric polynomial of degree $m$. The gallery probability conditional on the anchor is
\[
 P(g\mid i,B)=\binom{|B|-1-m}{K-1-m}^{-1}
 \frac{e_m(\{r_i(j):j\in g\setminus\{i\}\})}
      {e_m(\{r_i(j):j\in B\setminus\{i\}\})}.
\]
Several partner sets can generate the same gallery, so the expression sums over all such sets. The common combinatorial factor cancels upon normalization. We can use $\log P(g\mid i,B)$ as a known offset in cross-entropy. Suppose queries and galleries are conditionally independent given the image, all roles have positive probability, and the model can represent the required scores. At the correctly normalized posterior, the optimal score difference between any comparable images equals their query log-likelihood difference. If these comparisons connect the entire pool, only a query-dependent additive constant remains unidentified.

In an enumerated simulation with seven images and five query states, the maximum absolute error in centered log-likelihoods is below $4\times 10^{-7}$. Removing the offset in the two-partner setting yields an error of 0.274. Matched-backbone ablations on real EEG show no consistent gain.

The additive constant matters for reference calibration. If $s(q,i)=\log[p(q\mid i)/p(q)]+c(q)$, then at $\beta=1$, $\mathbb E_{p(q)}\exp s(q,i)=\mathbb E_{p(q\mid i)}\exp c(q)$, which may vary by image. Within-gallery rankings alone leave the reference moment undetermined. A likelihood-ratio interpretation also requires specifying the score scale and reference distribution.

\paragraph{Rotation over all roles and inverse propensity correction.}
Candidates in the same gallery have different probabilities of anchoring it. Inverse probability weighting estimates the mean loss under uniform roles \citep{horvitz1952sampling}. For a fixed gallery $g$ of size $K$, let $\ell_i$ denote the loss with the genuine EEG for image $i$ and $a_g(i)>0$ its conditional training anchor probability. Given the gallery and role losses,
\[
 \mathbb E_{Y\sim a_g}\left[\frac{\ell_Y}{K a_g(Y)}\mid g\right]
   = \frac{1}{K}\sum_{i\in g}\ell_i .
\]
Both sides can be multiplied by $w(g)=1+2D_{\rm KL}(a_g\|U_K)$. Evaluating the right-hand side by rotating all roles removes the conditional variance from sampling one anchor. Two-partner training uses four candidates, visual temperature 0.05, and hard-component weight 0.6. All arms share a uniform contrastive parent checkpoint, validation epoch selection rule, seeds, and fitting data. The exact-offset ablation changes only the offset at fixed backbone and budget.

\begin{table}[H]
\centering\small
\caption{Mean measured seconds per fit in the matched intervention arms. U denotes uniform contrastive training, R genuine rotation, W weighted rotation, and I weighted inverse propensity correction for the anchor. Times include checkpoint selection, saving, and computation of test pair scores. FLOP counts may differ.}
\label{tab:decoder-cost}
\begin{tabular*}{\linewidth}{@{\extracolsep{\fill}}lrrrr@{}}
\toprule
Dataset & Uniform (U) & Rotation (R) & Weighted rotation (W) & Inverse propensity (I) \\ \midrule
THINGS-EEG2 & 0.81 & 0.96 & 0.94 & 0.94 \\
Alljoined-1.6M & 1.35 & 1.29 & 1.29 & 1.28 \\
ORHA & 0.18 & 0.20 & 0.20 & 0.21 \\
\bottomrule
\end{tabular*}

\end{table}

\paragraph{Ablation comparators.}
Tables~\ref{tab:abl-things}, \ref{tab:abl-alljoined}, and~\ref{tab:abl-orha} compare training strategies by cohort. Tables~\ref{tab:abl-adapt} and~\ref{tab:abl-scale} examine adaptation and calibration components. Columns report left-minus-right Top-1 differences with paired 95\% intervals in pp. The exact-offset reference omits the offset, and the averaging reference uses single-trial training. All tests use single trials.

\begin{table}[H]
\centering\small
\caption{Training ablations on THINGS-EEG2.}
\label{tab:abl-things}
\setlength{\tabcolsep}{3pt}
\adjustbox{max width=\linewidth}{\begin{tabular}{@{}lrrrrrr@{}}
\toprule
Setting & Exact offset & R$-$U & W$-$R & W$-$I & W$-$U & Averaging \\ \midrule
4/Random & $-0.04$ $[-0.14, 0.05]$ & $+0.03$ $[-0.03, 0.10]$ & $-0.03$ $[-0.09, 0.01]$ & $-0.04$ $[-0.21, 0.10]$ & $0.00$ $[-0.06, 0.06]$ & $-0.54$ $[-0.66, -0.42]$ \\
4/TH & $-0.04$ $[-0.14, 0.06]$ & $+0.06$ $[-0.03, 0.17]$ & $-0.02$ $[-0.09, 0.05]$ & $+0.03$ $[-0.14, 0.20]$ & $+0.05$ $[-0.01, 0.11]$ & $-0.46$ $[-0.63, -0.28]$ \\
4/BH & $+0.02$ $[-0.14, 0.19]$ & $+0.08$ $[0.03, 0.13]$ & $+0.01$ $[-0.03, 0.04]$ & $0.00$ $[-0.12, 0.11]$ & $+0.08$ $[0.05, 0.12]$ & $-0.56$ $[-0.74, -0.38]$ \\
4/SH & $+0.05$ $[-0.09, 0.20]$ & $+0.09$ $[0.00, 0.19]$ & $-0.04$ $[-0.11, 0.02]$ & $+0.03$ $[-0.14, 0.21]$ & $+0.06$ $[-0.03, 0.16]$ & $-0.43$ $[-0.60, -0.25]$ \\
4/CM & $-0.05$ $[-0.17, 0.07]$ & $+0.07$ $[0.01, 0.15]$ & $-0.01$ $[-0.05, 0.02]$ & $0.00$ $[-0.18, 0.16]$ & $+0.06$ $[0.00, 0.15]$ & $-0.53$ $[-0.61, -0.44]$ \\
4/Uniform & $-0.04$ $[-0.15, 0.08]$ & $+0.04$ $[-0.01, 0.10]$ & $-0.02$ $[-0.07, 0.02]$ & $-0.04$ $[-0.21, 0.10]$ & $+0.02$ $[-0.02, 0.08]$ & $-0.55$ $[-0.65, -0.45]$ \\
8/Random & $-0.04$ $[-0.20, 0.15]$ & $+0.05$ $[-0.01, 0.14]$ & $0.00$ $[-0.02, 0.01]$ & $-0.06$ $[-0.23, 0.10]$ & $+0.05$ $[-0.01, 0.14]$ & $-0.62$ $[-0.75, -0.49]$ \\
8/TH & $-0.02$ $[-0.23, 0.23]$ & $+0.03$ $[-0.09, 0.18]$ & $+0.02$ $[-0.05, 0.08]$ & $+0.03$ $[-0.16, 0.24]$ & $+0.06$ $[-0.06, 0.20]$ & $-0.35$ $[-0.53, -0.16]$ \\
8/BH & $-0.02$ $[-0.18, 0.16]$ & $+0.03$ $[-0.05, 0.11]$ & $-0.01$ $[-0.07, 0.04]$ & $-0.01$ $[-0.17, 0.13]$ & $+0.03$ $[-0.06, 0.12]$ & $-0.51$ $[-0.68, -0.34]$ \\
8/SH & $-0.07$ $[-0.23, 0.06]$ & $+0.03$ $[-0.07, 0.15]$ & $0.00$ $[-0.05, 0.05]$ & $-0.03$ $[-0.21, 0.14]$ & $+0.03$ $[-0.10, 0.17]$ & $-0.46$ $[-0.60, -0.32]$ \\
8/CM & $-0.04$ $[-0.18, 0.13]$ & $+0.03$ $[-0.04, 0.12]$ & $-0.01$ $[-0.04, 0.01]$ & $-0.02$ $[-0.16, 0.12]$ & $+0.02$ $[-0.06, 0.12]$ & $-0.53$ $[-0.64, -0.42]$ \\
8/Uniform & $-0.03$ $[-0.17, 0.14]$ & $+0.03$ $[-0.03, 0.11]$ & $-0.01$ $[-0.07, 0.03]$ & $-0.06$ $[-0.25, 0.09]$ & $+0.02$ $[-0.04, 0.10]$ & $-0.62$ $[-0.72, -0.49]$ \\
Full & $-0.06$ $[-0.13, 0.01]$ & $-0.01$ $[-0.13, 0.10]$ & $+0.02$ $[-0.04, 0.08]$ & $-0.01$ $[-0.14, 0.10]$ & $+0.01$ $[-0.11, 0.11]$ & $-0.14$ $[-0.31, 0.00]$ \\
\bottomrule
\end{tabular}}

\end{table}

\begin{table}[H]
\centering\small
\caption{Training ablations on Alljoined-1.6M.}
\label{tab:abl-alljoined}
\setlength{\tabcolsep}{3pt}
\adjustbox{max width=\linewidth}{\begin{tabular}{@{}lrrrrrr@{}}
\toprule
Setting & Exact offset & R$-$U & W$-$R & W$-$I & W$-$U & Averaging \\ \midrule
4/Random & $-0.16$ $[-0.57, 0.31]$ & $-0.33$ $[-0.71, -0.02]$ & $+0.01$ $[-0.01, 0.04]$ & $+0.59$ $[0.23, 0.98]$ & $-0.32$ $[-0.71, 0.01]$ & $+0.17$ $[-0.03, 0.49]$ \\
4/TH & $-0.51$ $[-1.39, 0.33]$ & $-0.22$ $[-0.49, 0.06]$ & $-0.06$ $[-0.19, 0.09]$ & $-0.04$ $[-0.61, 0.61]$ & $-0.28$ $[-0.53, -0.03]$ & $+0.06$ $[-0.12, 0.25]$ \\
4/BH & $-0.26$ $[-0.68, 0.16]$ & $-0.29$ $[-0.59, -0.05]$ & $-0.01$ $[-0.09, 0.10]$ & $+0.29$ $[-0.14, 0.78]$ & $-0.30$ $[-0.61, -0.06]$ & $+0.05$ $[-0.13, 0.23]$ \\
4/SH & $-0.50$ $[-0.92, -0.10]$ & $-0.20$ $[-0.44, -0.01]$ & $+0.03$ $[-0.08, 0.15]$ & $+0.63$ $[0.14, 1.15]$ & $-0.17$ $[-0.46, 0.04]$ & $+0.12$ $[-0.07, 0.30]$ \\
4/CM & $-0.16$ $[-0.46, 0.17]$ & $-0.29$ $[-0.57, -0.06]$ & $+0.01$ $[-0.01, 0.05]$ & $+0.65$ $[0.33, 0.98]$ & $-0.28$ $[-0.55, -0.06]$ & $+0.20$ $[0.05, 0.40]$ \\
4/Uniform & $-0.18$ $[-0.58, 0.27]$ & $-0.38$ $[-0.78, -0.06]$ & $0.00$ $[-0.02, 0.02]$ & $+0.61$ $[0.24, 0.99]$ & $-0.39$ $[-0.78, -0.06]$ & $+0.23$ $[0.02, 0.57]$ \\
8/Random & $-0.24$ $[-0.44, 0.00]$ & $-0.25$ $[-0.49, -0.05]$ & $-0.02$ $[-0.04, -0.01]$ & $+0.44$ $[0.18, 0.71]$ & $-0.27$ $[-0.52, -0.07]$ & $+0.13$ $[-0.01, 0.36]$ \\
8/TH & $-0.42$ $[-1.07, 0.19]$ & $-0.21$ $[-0.45, -0.01]$ & $-0.01$ $[-0.07, 0.06]$ & $+0.11$ $[-0.43, 0.69]$ & $-0.22$ $[-0.46, -0.03]$ & $+0.13$ $[-0.09, 0.35]$ \\
8/BH & $-0.18$ $[-0.38, -0.01]$ & $-0.23$ $[-0.39, -0.08]$ & $-0.01$ $[-0.05, 0.02]$ & $+0.43$ $[0.10, 0.76]$ & $-0.24$ $[-0.42, -0.07]$ & $+0.16$ $[-0.01, 0.35]$ \\
8/SH & $-0.26$ $[-0.54, 0.03]$ & $-0.23$ $[-0.49, 0.00]$ & $-0.01$ $[-0.07, 0.04]$ & $+0.40$ $[0.11, 0.69]$ & $-0.24$ $[-0.54, 0.01]$ & $+0.11$ $[-0.10, 0.38]$ \\
8/CM & $-0.16$ $[-0.40, 0.10]$ & $-0.30$ $[-0.54, -0.09]$ & $-0.02$ $[-0.06, 0.02]$ & $+0.39$ $[0.09, 0.69]$ & $-0.32$ $[-0.58, -0.09]$ & $+0.20$ $[0.05, 0.40]$ \\
8/Uniform & $-0.18$ $[-0.45, 0.12]$ & $-0.26$ $[-0.53, -0.04]$ & $-0.01$ $[-0.02, 0.01]$ & $+0.50$ $[0.20, 0.81]$ & $-0.27$ $[-0.54, -0.05]$ & $+0.15$ $[0.02, 0.36]$ \\
Full & $+0.06$ $[-0.12, 0.23]$ & $-0.04$ $[-0.15, 0.06]$ & $+0.01$ $[-0.04, 0.05]$ & $+0.03$ $[-0.08, 0.13]$ & $-0.04$ $[-0.15, 0.06]$ & $-0.03$ $[-0.12, 0.06]$ \\
\bottomrule
\end{tabular}}

\end{table}

\begin{table}[H]
\centering\small
\caption{Training ablations on ORHA.}
\label{tab:abl-orha}
\setlength{\tabcolsep}{3pt}
\adjustbox{max width=\linewidth}{\begin{tabular}{@{}lrrrrrr@{}}
\toprule
Setting & Exact offset & R$-$U & W$-$R & W$-$I & W$-$U & Averaging \\ \midrule
4/Random & $-0.02$ $[-0.25, 0.22]$ & $-0.05$ $[-0.16, 0.06]$ & $0.00$ $[-0.07, 0.07]$ & $-0.04$ $[-0.18, 0.10]$ & $-0.05$ $[-0.16, 0.06]$ & $-0.01$ $[-0.16, 0.13]$ \\
4/TH & $+0.20$ $[-0.15, 0.57]$ & $-0.10$ $[-0.31, 0.11]$ & $-0.04$ $[-0.17, 0.09]$ & $+0.03$ $[-0.20, 0.27]$ & $-0.14$ $[-0.30, 0.03]$ & $+0.07$ $[-0.13, 0.27]$ \\
4/BH & $+0.07$ $[-0.30, 0.45]$ & $-0.10$ $[-0.28, 0.09]$ & $-0.04$ $[-0.16, 0.08]$ & $+0.04$ $[-0.20, 0.29]$ & $-0.14$ $[-0.29, 0.01]$ & $-0.03$ $[-0.24, 0.16]$ \\
4/SH & $+0.40$ $[0.05, 0.76]$ & $-0.01$ $[-0.22, 0.20]$ & $-0.01$ $[-0.10, 0.09]$ & $+0.10$ $[-0.21, 0.41]$ & $-0.02$ $[-0.23, 0.19]$ & $-0.19$ $[-0.44, 0.06]$ \\
4/CM & $+0.16$ $[-0.11, 0.44]$ & $-0.04$ $[-0.17, 0.10]$ & $+0.01$ $[-0.07, 0.09]$ & $+0.07$ $[-0.13, 0.27]$ & $-0.03$ $[-0.15, 0.09]$ & $-0.03$ $[-0.20, 0.14]$ \\
4/Uniform & $-0.04$ $[-0.26, 0.18]$ & $-0.08$ $[-0.18, 0.03]$ & $+0.02$ $[-0.05, 0.09]$ & $+0.03$ $[-0.08, 0.14]$ & $-0.06$ $[-0.16, 0.05]$ & $-0.01$ $[-0.13, 0.12]$ \\
8/Random & $+0.06$ $[-0.16, 0.28]$ & $-0.08$ $[-0.20, 0.04]$ & $+0.05$ $[-0.03, 0.13]$ & $+0.10$ $[-0.07, 0.25]$ & $-0.03$ $[-0.14, 0.08]$ & $+0.04$ $[-0.11, 0.18]$ \\
8/TH & $+0.31$ $[-0.07, 0.70]$ & $-0.07$ $[-0.24, 0.11]$ & $-0.03$ $[-0.14, 0.07]$ & $-0.10$ $[-0.32, 0.11]$ & $-0.10$ $[-0.25, 0.06]$ & $+0.06$ $[-0.12, 0.24]$ \\
8/BH & $-0.03$ $[-0.33, 0.26]$ & $-0.08$ $[-0.21, 0.06]$ & $-0.05$ $[-0.14, 0.04]$ & $-0.05$ $[-0.21, 0.11]$ & $-0.13$ $[-0.25, 0.00]$ & $0.00$ $[-0.16, 0.15]$ \\
8/SH & $-0.05$ $[-0.35, 0.25]$ & $-0.15$ $[-0.30, 0.00]$ & $-0.03$ $[-0.13, 0.06]$ & $-0.02$ $[-0.25, 0.22]$ & $-0.18$ $[-0.34, -0.04]$ & $+0.07$ $[-0.14, 0.28]$ \\
8/CM & $+0.01$ $[-0.22, 0.24]$ & $-0.06$ $[-0.18, 0.07]$ & $+0.01$ $[-0.07, 0.10]$ & $-0.01$ $[-0.16, 0.12]$ & $-0.05$ $[-0.14, 0.05]$ & $+0.04$ $[-0.10, 0.18]$ \\
8/Uniform & $+0.05$ $[-0.18, 0.28]$ & $-0.05$ $[-0.16, 0.08]$ & $+0.03$ $[-0.05, 0.11]$ & $+0.05$ $[-0.10, 0.19]$ & $-0.02$ $[-0.12, 0.09]$ & $+0.02$ $[-0.11, 0.15]$ \\
Full & $+0.14$ $[-0.10, 0.39]$ & $-0.07$ $[-0.20, 0.07]$ & $+0.03$ $[-0.05, 0.12]$ & $+0.06$ $[-0.12, 0.24]$ & $-0.04$ $[-0.17, 0.10]$ & $+0.15$ $[-0.04, 0.34]$ \\
\bottomrule
\end{tabular}}

\end{table}

\begin{table}[H]
\centering\small
\caption{Personal adaptation and trial averaging from a shared parent. The first four effect columns subtract direct parent inference from adaptation. The last two subtract averaging enabled from disabled during adaptation of the same THINGS parent. Values are in pp with paired 95\% intervals.}
\label{tab:abl-adapt}
\setlength{\tabcolsep}{3pt}
\adjustbox{max width=\linewidth}{\begin{tabular}{@{}lrrrrrr@{}}
\toprule
Setting & THINGS Cond. & THINGS Uniform & Alljoined & ORHA & No avg. (Cond.) & No avg. (Uniform) \\ \midrule
4/Random & $+9.47$ $[8.18, 11.00]$ & $+9.49$ $[8.25, 10.95]$ & $+1.58$ $[0.89, 2.26]$ & $+0.57$ $[0.31, 0.83]$ & $+0.28$ $[0.17, 0.39]$ & $+0.31$ $[0.20, 0.41]$ \\
4/TH & $+6.93$ $[5.65, 8.41]$ & $+6.98$ $[5.72, 8.41]$ & $+0.39$ $[-0.31, 1.16]$ & $+0.26$ $[-0.05, 0.57]$ & $+0.21$ $[0.00, 0.39]$ & $+0.13$ $[-0.05, 0.31]$ \\
4/BH & $+7.52$ $[6.20, 9.07]$ & $+7.58$ $[6.28, 9.07]$ & $+0.89$ $[0.35, 1.44]$ & $+0.22$ $[-0.08, 0.51]$ & $+0.25$ $[0.07, 0.41]$ & $+0.23$ $[0.11, 0.36]$ \\
4/SH & $+7.51$ $[6.21, 9.03]$ & $+7.48$ $[6.18, 8.99]$ & $+1.03$ $[0.25, 1.77]$ & $0.00$ $[-0.30, 0.33]$ & $+0.18$ $[0.05, 0.30]$ & $+0.20$ $[0.05, 0.34]$ \\
4/CM & $+8.04$ $[6.67, 9.71]$ & $+8.12$ $[6.77, 9.75]$ & $+1.16$ $[0.61, 1.67]$ & $+0.21$ $[-0.03, 0.46]$ & $+0.26$ $[0.13, 0.39]$ & $+0.26$ $[0.17, 0.36]$ \\
4/Uniform & $+9.54$ $[8.23, 11.09]$ & $+9.59$ $[8.34, 11.05]$ & $+1.58$ $[0.84, 2.31]$ & $+0.52$ $[0.28, 0.76]$ & $+0.25$ $[0.15, 0.35]$ & $+0.28$ $[0.18, 0.38]$ \\
8/Random & $+11.14$ $[9.60, 12.88]$ & $+11.17$ $[9.69, 12.88]$ & $+1.29$ $[0.68, 1.89]$ & $+0.40$ $[0.13, 0.67]$ & $+0.18$ $[0.05, 0.30]$ & $+0.25$ $[0.13, 0.36]$ \\
8/TH & $+7.29$ $[6.02, 8.70]$ & $+7.17$ $[5.72, 8.71]$ & $+0.29$ $[-0.01, 0.61]$ & $+0.28$ $[0.00, 0.57]$ & $-0.01$ $[-0.24, 0.22]$ & $+0.16$ $[0.01, 0.31]$ \\
8/BH & $+8.64$ $[7.25, 10.21]$ & $+8.60$ $[7.20, 10.16]$ & $+0.83$ $[0.37, 1.27]$ & $+0.35$ $[0.07, 0.63]$ & $+0.16$ $[0.01, 0.32]$ & $+0.22$ $[0.08, 0.34]$ \\
8/SH & $+8.55$ $[7.21, 10.06]$ & $+8.69$ $[7.36, 10.18]$ & $+0.97$ $[0.48, 1.41]$ & $+0.26$ $[-0.04, 0.56]$ & $+0.28$ $[0.08, 0.48]$ & $+0.23$ $[0.02, 0.45]$ \\
8/CM & $+9.40$ $[7.88, 11.14]$ & $+9.50$ $[8.01, 11.21]$ & $+0.99$ $[0.52, 1.47]$ & $+0.36$ $[0.12, 0.60]$ & $+0.21$ $[0.04, 0.36]$ & $+0.20$ $[0.09, 0.32]$ \\
8/Uniform & $+11.10$ $[9.57, 12.83]$ & $+11.14$ $[9.68, 12.81]$ & $+1.28$ $[0.67, 1.89]$ & $+0.41$ $[0.16, 0.66]$ & $+0.21$ $[0.07, 0.34]$ & $+0.27$ $[0.12, 0.39]$ \\
Full & $+4.20$ $[3.45, 5.03]$ & $+4.29$ $[3.47, 5.21]$ & $+0.20$ $[0.06, 0.36]$ & $+0.27$ $[0.01, 0.52]$ & $+0.14$ $[0.06, 0.23]$ & $+0.10$ $[-0.03, 0.21]$ \\
\bottomrule
\end{tabular}}

\end{table}

\begin{table}[H]
\centering\small
\caption{Calibration components when validation selects a location--scale variant. Values give full calibration minus removal of the indicated location or scale coefficient (pp). Removing location gives zero difference when its coefficient is zero.}
\label{tab:abl-scale}
\begin{tabular*}{\linewidth}{@{\extracolsep{\fill}}lrrrr@{}}
\toprule
Training & Retrieval & Removed & Top-1 gap (pp) & Paired 95\% CI \\ \midrule
Shared Alljoined-1.6M & 4/TH & Scale & $+0.24$ & $[0.07, 0.41]$ \\
Shared Alljoined-1.6M & 4/TH & Location & $+0.23$ & $[-0.06, 0.51]$ \\
Individual Alljoined-1.6M & 8/CM & Scale & $-0.09$ & $[-0.19, 0.01]$ \\
Individual Alljoined-1.6M & 8/CM & Location & $-0.02$ & $[-0.08, 0.03]$ \\
Individual Alljoined-1.6M & 8/Random & Scale & $-0.08$ & $[-0.15, 0.00]$ \\
Individual Alljoined-1.6M & 8/Random & Location & $0.00$ & $[0.00, 0.00]$ \\
Individual Alljoined-1.6M & 8/SH & Scale & $-0.06$ & $[-0.25, 0.11]$ \\
Individual Alljoined-1.6M & 8/SH & Location & $-0.02$ & $[-0.14, 0.09]$ \\
Individual Alljoined-1.6M & 8/TH & Scale & $+0.64$ & $[0.42, 0.89]$ \\
Individual Alljoined-1.6M & 8/TH & Location & $+0.06$ & $[-0.11, 0.22]$ \\
\bottomrule
\end{tabular*}

\end{table}

Tables~\ref{tab:decoder-qdg} and~\ref{tab:decoder-qdg-eight} report four- and eight-way calibration comparisons for the validation-selected configurations. We archive the sources of the numerical results, baseline weights, alternative configurations, and records for each participant, seed, and fold.

\end{document}